\ifdefined\PACEReview
\documentclass[preprint,12pt,a4paper]{elsarticle}
\usepackage[margin=18mm]{geometry}
\else
\documentclass[5p,times,a4paper]{elsarticle}
\fi
\biboptions{sort&compress}
\usepackage{amsmath,amssymb,amsthm,bm,booktabs,tabularx,array,enumitem,xcolor}
\usepackage{colortbl}
\ifdefined\PACEReview\else\usepackage{flushend}\fi
\usepackage{soul}
\sethlcolor{yellow}
\usepackage{placeins}
\usepackage{algorithm}
\usepackage[indLines=true,noEnd=false]{algpseudocodex}
\tikzset{algpxIndentLine/.style={draw=black!55,line width=0.35pt}}
\setlist{nosep,leftmargin=*}
\newcommand{\sg}{\operatorname{sg}}
\newcommand{\clip}{\operatorname{clip}}
\makeatletter
\AddToHook{cmd/ps@pprintTitle/after}{%
  \let\pace@footer\@oddfoot
  \def\@oddfoot{\pace@footer\unskip}\let\@evenfoot\@oddfoot}
\AtBeginDocument{\@fleqnfalse\@mathmargin=\@centering}
\makeatother
\definecolor{oursrow}{HTML}{F1EDFA}
\newcommand{\modelicon}[1]{\raisebox{-0.13em}{\setkeys{Gin}{height=0.95em,width=0.95em,keepaspectratio}#1}\hspace{0.35em}}
\usepackage{xurl}
\usepackage[hidelinks]{hyperref}
\journal{Knowledge-Based Systems}
\begin{document}
\begin{frontmatter}
\title{PACE: Planning-aware curvature regularization with exemptions for long-horizon planning}
\author[1]{Xiao Zhang}
\author[1]{Xiangyu Li}
\author[1]{Juntao Lyu}
\author[1]{Hanbing Liu}
\author[1]{He Liu}
\author[2]{Qianchuan Zhao}
\author[1]{Tianyu Hu\corref{correspondence}}
\ead{tianyu@ustb.edu.cn}
\author[1]{Huimin Ma\corref{correspondence}}
\ead{mhmpub@ustb.edu.cn}
\cortext[correspondence]{Corresponding authors: Tianyu Hu and Huimin Ma.}
\affiliation[1]{organization={School of Computer and Communication Engineering, University of Science and Technology Beijing},city={Beijing},postcode={100080},country={China}}
\affiliation[2]{organization={Department of Automation, Tsinghua University},city={Beijing},postcode={100084},country={China}}
\begin{abstract}
Long-horizon planning requires large language model (LLM) agents to sustain interdependent decisions while revising plans when new information reveals a conflict. However, next-token prediction is not designed specifically for planning and does not directly target how representations evolve across successive planning decisions. Repeated turns in representation trajectories may disrupt coherent planning, but necessary plan revisions can also produce large directional changes. To reduce unnecessary turns while preserving necessary adjustments, we propose Planning-Aware Curvature Regularization with Exemptions (PACE). PACE penalizes directional changes across three consecutive action representations and selectively relaxes the penalty to accommodate plan revisions. During curvature-guided planning imitation, hidden-state changes and prediction uncertainty jointly soften the penalty at potential planning transitions. During feedback-guided planning refinement, a process reward model assesses planning-action quality, and large turns associated with high-quality actions are exempted from the curvature penalty. On DeepPlanning's Shopping and Travel tasks, PACE achieves an average task success rate of 60.00\% using a 27B-parameter backbone, the highest among the compared systems, including leading closed-source models and much larger open-weight models. Ablation studies show that curvature regularization and selective exemptions both improve task success. Selected trajectory analyses further illustrate more coherent progression while retaining local turns during plan revisions. These results show that jointly encouraging representation continuity and preserving necessary turns can improve long-horizon planning.
\end{abstract}
\end{frontmatter}
\section{Introduction}
Long-horizon planning is a key capability for large language model (LLM) agents to complete complex tasks autonomously, supporting greater automation and efficiency in complex workflows~\citep{react,toolformer}. These tasks require agents to gather information through sustained interaction and coordinate multiple interdependent decisions. Successful task completion requires subsequent decisions to remain compatible with earlier choices and constraints, while allowing timely plan revisions in response to new information: a locally plausible action may conflict with existing arrangements, and environmental feedback may invalidate the current plan~\citep{planbench,travel,deepplanning}.

To improve long-horizon planning, existing studies explore inference-time methods that decompose complex goals~\citep{reactree}, coordinate subtask dependencies~\citep{tdp}, and search candidate decision paths~\citep{hypermcts} to reduce planning complexity and interference between decisions. However, these methods primarily improve the organization of planning, while the underlying model representations remain shaped largely by next-token prediction~\citep{qwen3report}. Although this objective enables models to learn planning-related knowledge, it is not designed specifically to optimize how representations evolve across successive planning decisions. Repeated turns in planning representations may disrupt coherent progress. Prior work shows that locally straighter latent trajectories can facilitate planning optimization~\citep{temporalstraightening}. However, necessary plan revisions prompted by new information can also produce substantial directional changes. Reducing unnecessary repeated turns in representation trajectories while preserving such adaptive revisions therefore remains a challenge in long-horizon planning.

To reduce unnecessary turns in planning representations while preserving necessary plan revisions, we propose Planning-Aware Curvature Regularization with Exemptions (PACE). PACE represents each planning decision using the hidden state associated with a complete action. The displacement between successive decision representations describes the direction in which the representation trajectory progresses. Curvature regularization penalizes changes in direction between consecutive displacements to discourage repeated turns along the trajectory. However, necessary plan revisions can also produce large turns, so applying this penalty uniformly may hinder adaptation. We therefore propose selective curvature exemptions that relax the penalty based on signs of planning transitions and the quality of the associated actions. PACE first learns from expert trajectories and then improves through interaction with the environment. During curvature-guided planning imitation, we use the current policy $\pi_\theta$ to measure both relative changes in action representations and predictive entropy. When both are high, we reduce the penalty on the corresponding turn. During feedback-guided planning refinement, process feedback exempts large turns associated with high-quality actions.

We evaluate PACE on DeepPlanning's Shopping and Travel tasks~\citep{deepplanning}. Shopping emphasizes constraints on individual product choices, while Travel emphasizes dependencies across itinerary decisions, allowing us to examine whether curvature regularization helps successive decisions remain consistent. Built on a 27B-parameter model, PACE achieves the highest reported average task success of 60.00\% among the compared systems, which include leading closed-source models and a model with 2.4 trillion parameters~\citep{qwen38weights}. This result highlights the potential to improve smaller models by shaping how their representations evolve during planning. Ablation studies show that curvature regularization reduces unnecessary turns in representation trajectories, while selective exemptions further improve task performance. These findings indicate that planning benefits from both continuity across decisions and flexibility to change direction when needed. Trajectory and behavioral analyses further illustrate how these mechanisms affect planning decisions.

Our main contributions are summarized as follows.
\begin{enumerate}
\item We propose a curvature-regularized training framework for long-horizon planning with LLMs. The framework treats complete actions as decision units and penalizes directional changes across their representations to discourage repeated turns between successive planning steps.
\item We propose selective curvature exemptions based on signals of planning transitions and feedback on action quality. These exemptions soften the penalty at potential transitions during curvature-guided planning imitation and exempt high-quality turns during feedback-guided planning refinement, helping maintain continuity without hindering necessary plan revisions.
\item Experiments show that PACE achieves the highest average task success among the compared systems on DeepPlanning while supporting consistency across planning decisions and allowing necessary plan revisions. Ablation studies further validate the effectiveness of curvature regularization and selective curvature exemptions.
\end{enumerate}

\section{Related work}\label{sec:related}
\subsection{Long-horizon planning with LLMs}
LLM agents complete multi-step tasks by interleaving reasoning, actions, and environment observations. ReAct combines reasoning with action, allowing agents to use environmental information as tasks progress~\citep{react}. Reflexion turns execution feedback into verbal reflections that support strategy revision in subsequent attempts~\citep{reflexion}. These works establish a foundation for planning and adaptation through interaction. For more complex long-horizon tasks, research further explores task organization and candidate decision search. ReAcTree organizes subgoals through hierarchical agent trees with control flow, making complex goals easier to solve~\citep{reactree}. TDP uses subtask dependency graphs and local replanning to reduce interference and error propagation across subtasks~\citep{tdp}. Other methods improve planning reliability through verification and search. PlanGEN combines constraint extraction, iterative verification, and algorithm selection to generate planning trajectories~\citep{plangen}, while HyperMCTS uses cross-trajectory feedback to guide candidate path search~\citep{hypermcts}. These methods mainly improve planning through task organization, execution feedback, and path search. PACE complements these approaches by regularizing directional changes across decision representations to discourage repeated turns, with selective exemptions to accommodate necessary plan revisions.

\subsection{Latent reasoning with LLMs}
Implicit CoT uses knowledge distillation to transfer explicit chain-of-thought reasoning into hidden states across model layers, reducing reliance on generating intermediate reasoning text~\citep{implicitcot}. However, this computation across layers does not explicitly construct a continuous reasoning state that is passed from one step to the next. Coconut formulates a continuous chain of thought by directly feeding the final hidden state of the current step back as the next input, enabling multi-step computation in latent space~\citep{coconut}. Yet decisions in multi-turn interactions vary in difficulty, so using latent reasoning throughout must still accommodate the need for explicit deliberation on complex decisions. ALAR addresses this need through adaptive dual-mode reasoning, using compact latent reasoning for routine decisions and switching to explicit chain-of-thought reasoning when deeper deliberation is needed. This improves the trade-off between accuracy and efficiency in agent reasoning~\citep{alar}. These methods progressively improve how reasoning is represented and how computation is allocated. Wang et al.~\citep{temporalstraightening} encourage locally straighter latent trajectories to facilitate planning. PACE applies discrete curvature regularization to action-boundary hidden states in autoregressive LLMs and uses stage-specific exemptions to preserve necessary plan revisions.

\section{Proposed method}\label{sec:method}
\subsection{Problem definition}\label{sec:problem}
We consider long-horizon planning in which an agent must coordinate a sequence of interdependent decisions to achieve a goal under local and global constraints. A task is specified by $x=(s_0,g,\mathcal C)$, where $s_0$ is the initial state, $g$ is the goal, and $\mathcal C$ is the constraint set. At step $t$, an LLM policy $\pi_\theta$ with parameters $\theta$ generates an action $a_t$ conditioned on the task and the available interaction history, then receives an environment observation $o_t$. The resulting trajectory is $\tau=(a_1,o_1,\ldots,a_T,o_T)$, whose length $T$ can vary across tasks and policies. Each action is a complete tool action or a planning step expressed in a predefined format and may contain multiple tokens. The objective is to learn a policy that completes the goal while satisfying the constraints on individual decisions and the overall plan. The definition also covers static planning, where an agent generates a complete plan from given information. For example, it may construct a full itinerary from supplied train schedules, hotel details, and a budget, then check whether the timing and cost satisfy the requirements. Since each step uses the supplied information without waiting for query or execution results, the intermediate observations $o_t$ are empty.

\begin{figure*}[!t]
\centering
\ifdim\textwidth<180mm
  \includegraphics[width=\textwidth]{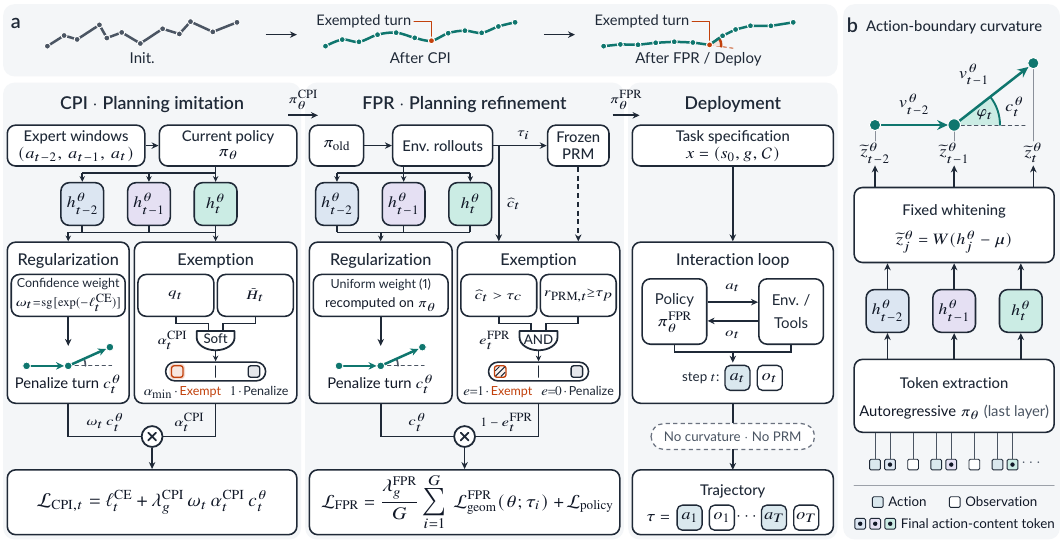}
\else
  \includegraphics{figures/Fig.1.pdf}
\fi
\caption{\textbf{PACE training, deployment and action-boundary curvature.}
\textbf{a}, The trajectories labeled ``Init.'', ``After CPI'' and ``After FPR / Deploy'' correspond to $\pi_\theta^0$, $\pi_\theta^{\mathrm{CPI}}$ and $\pi_\theta^{\mathrm{FPR}}$, respectively. Both training stages selectively exempt turns from curvature regularization. Curvature-guided planning imitation (CPI) applies a continuous weight $\alpha_t^{\mathrm{CPI}}\in[\alpha_{\min},1]$ that decreases when relative displacement and predictive entropy are both high. Feedback-guided planning refinement (FPR) uses a binary gate $e_t^{\mathrm{FPR}}\in\{0,1\}$. It sets the penalty to zero when rollout curvature exceeds $\tau_c$ and the frozen process reward model (PRM) assigns a step score of at least $\tau_p$. The diagram highlights the curvature pathway. The FPR policy loss $\mathcal{L}_{\mathrm{policy}}$ uses group-normalized advantages that combine environment rewards for completion and partial progress with rewards from the frozen PRM. Deployment requires only the policy and environment.
\textbf{b}, Dots mark the final content token of each action. Fixed whitening maps the three hidden states extracted at these tokens into a common space. The turning angle $\varphi_t$ between consecutive displacements $v_{t-2}^{\theta}$ and $v_{t-1}^{\theta}$ defines the curvature penalty $c_t^\theta$ for the window ending at $t$. The turn occurs at $\widetilde{z}_{t-1}^\theta$.}
\label{fig:main}
\end{figure*}

To learn a policy that achieves the goal while satisfying the constraints defined above, PACE adds curvature regularization to task training to discourage repeated turns in decision representations, as shown in Figure~\ref{fig:main}. Selective exemptions relax this penalty to accommodate the directional changes that may accompany necessary plan revisions. Prior studies have shown that first learning from demonstrations and then optimizing through reward feedback can improve agent task performance~\citep{cognidrive,toolspace}. PACE first performs curvature-guided planning imitation (CPI), learning planning actions from expert trajectories and using model-internal signals to identify potential planning transitions where the curvature penalty is softened. It then performs feedback-guided planning refinement (FPR), further optimizing the policy through interaction with the environment and using action-quality feedback to exempt turns associated with high-quality actions. The following sections introduce the representation space shared by both stages and their respective training objectives. Auxiliary computations for curvature regularization and exemptions are used only during training.

\subsection{Shared representation space and curvature measurement}\label{sec:geometry}
CPI and FPR measure planning trajectories in the same representation space, calibrated once using the initial model. Local curvature is computed from the directional change between two displacements formed by three consecutive step representations.

\paragraph{Step representations and reference space}
Each planning step expressed in a predefined format defines an action (Section~\ref{sec:problem}). Its representation $h_t^\theta\in\mathbb R^D$ is the final-layer hidden state at the final action-content token, where $D$ is the hidden-state dimension. Features within these hidden states can vary on different scales and be highly correlated, making an uncalibrated turning measure sensitive to the representation distribution. To reduce this influence, we use feature whitening to adjust scales and correlations while retaining all $D$ dimensions~\citep{whitening}. Before training, we use a frozen copy of the initial policy $\pi_\theta^0$ with parameters $\theta_0$ to estimate the mean $\mu$ and covariance $\widehat\Sigma$ of its hidden states on training trajectories. However, whitening directly with the estimated covariance can amplify noise in low-variance directions when samples are limited or features are highly correlated. We therefore apply covariance shrinkage, blending the estimated covariance with a scaled identity matrix to draw directional variance estimates toward their average and stabilize whitening~\citep{ledoitwolf}. With the eigendecomposition $\Sigma_\rho=U\operatorname{diag}(\lambda_1,\dots,\lambda_D)U^\top$, we obtain
\begin{align}
\Sigma_\rho&=(1-\rho)\widehat\Sigma+\rho\,\frac{\operatorname{tr}(\widehat\Sigma)}D I,\label{eq:cov-shrinkage}\\
W&=U\operatorname{diag}\bigl(\max(\lambda_j,\epsilon)^{-1/2}\bigr)U^\top,\label{eq:whitening}\\
\widetilde z_t^\theta&=W(h_t^\theta-\mu)\in\mathbb R^D.\label{eq:calibrated-state}
\end{align}
Here $\rho\in[0,1]$ controls covariance shrinkage. As shown in Eq.~\eqref{eq:whitening}, $W$ transforms representations into the covariance eigenbasis, rescales them by the inverse estimated standard deviations, and maps them back to the original feature basis. The eigenvalue floor $\epsilon>0$ limits amplification of low-variance directions. After calibration, $\mu$ and $W$ remain fixed throughout CPI and FPR and transform the representations of the current policy, the initial checkpoint and the rollout policy on the same scale.

\paragraph{Curvature measurement}
We index each three-action window by its final action $a_t$. The triplet $(\widetilde z_{t-2}^\theta,\widetilde z_{t-1}^\theta,\widetilde z_t^\theta)$ defines a turn at $\widetilde z_{t-1}^\theta$. For adjacent states we compute the displacement and its stabilized direction,
\begin{equation}
\begin{aligned}
v_j^\theta&=\widetilde z_{j+1}^\theta-\widetilde z_j^\theta,\qquad 1\le j<T,\\
u_j^\theta&=\frac{v_j^\theta}{\sqrt{\|v_j^\theta\|_2^2+\delta^2}}.
\end{aligned}
\end{equation}
The curvature penalty measures how much the direction changes across the window~\citep{temporalstraightening}.
\begin{equation}
c_t^\theta=1-\langle u_{t-2}^\theta,u_{t-1}^\theta\rangle,\qquad 3\le t\le T.
\label{eq:turn}
\end{equation}
Both stages use $\delta=10^{-6}$, so the squared norm in the denominator is offset by $10^{-12}$ before taking the square root. When both lengths are large relative to $\delta$, $c_t^\theta$ approximates $1-\cos\varphi_t$, where $\varphi_t$ is the angle between $v_{t-2}^\theta$ and $v_{t-1}^\theta$. Aligned directions yield values near zero and opposing directions yield values near two. In CPI, we use the frozen initial policy $\pi_\theta^0$ to determine which expert windows are valid. This prevents the current policy from avoiding the penalty by shrinking its displacements. The valid endpoints form the set
\begin{equation}
\begin{aligned}
\mathcal V_0(\tau)=\{t:\;&3\le t\le T,\\
 &\min(\|v_{t-2}^{\theta_0}\|_2,\|v_{t-1}^{\theta_0}\|_2)>\xi\}.
\end{aligned}
\end{equation}
We fix the valid endpoints before CPI using $\xi=10^{-6}$. Trajectories with fewer than three actions have no turns and receive zero geometric loss.

\subsection{Stage I: Curvature-guided planning imitation}\label{sec:cpi}
CPI learns action decisions from expert trajectories while using curvature regularization to encourage continuity between planning-step representations. To prevent curvature constraints from interfering with action learning, we derive an imitation-readiness weight $\omega_t$ (the confidence weight in Fig.~\ref{fig:main}) from the current model's prediction loss on expert actions, gradually strengthening the curvature constraint as these actions are learned. Necessary plan revisions may also change the direction of subsequent decisions, producing large turns in the representation trajectory and thus incurring strong curvature penalties. To avoid suppressing such adjustments, we propose selective curvature exemption to reduce the penalties on these turns.

\paragraph{Internal-signal soft exemption}
Subgoal switches, constraint conflicts, and plan revisions can produce substantial changes in planning representations. For example, in Travel, discovering that a train arrives after the hotel's check-in deadline requires a shift to an alternative itinerary. Penalizing all turns equally may therefore suppress necessary adjustments. We combine representation changes with predictive uncertainty to adjust the curvature penalty at each step. A pronounced change accompanied by high entropy may indicate a transition between candidate continuations and receives a weaker penalty. A similarly large change with low entropy lacks this uncertainty signal and retains a stronger penalty. Entropy controls regularization strength without determining whether an action is correct. Reusing the displacement $v_j^\theta$ defined above, we define the relative displacement $\nu_j$ and its bounded transformation $q_t$ as
\begin{equation}
\begin{aligned}
\nu_j&=\frac{\|v_j^\theta\|_2}{\|\widetilde z_j^{\theta}\|_2+\varepsilon_n},\qquad \varepsilon_n>0,\\[4pt]
q_t&=\frac{\max(\nu_{t-2},\nu_{t-1})}{1+\max(\nu_{t-2},\nu_{t-1})}.
\end{aligned}\label{eq:cpi-evidence}
\end{equation}
A large $q_t$ indicates a pronounced change in the window ending at $a_t$. Let $H_t$ denote the current policy's mean predictive entropy over the tokens of this final action, conditioned on the demonstrated history and the preceding tokens of $a_t$. We normalize it by the maximum token entropy,
\begin{equation}
\bar H_t=\frac{H_t}{\log|\mathcal A|},
\label{eq:cpi-entropy}
\end{equation}
where $\mathcal A$ is the vocabulary, giving $\bar H_t\in[0,1]$. The soft penalty weight is
\begin{equation}
\begin{gathered}
\alpha_t^{\mathrm{CPI}}=1-(1-\alpha_{\min})q_t\bar H_t,\\[2pt]
0<\alpha_{\min}<1.
\end{gathered}\label{eq:cpi-weight}
\end{equation}
The superscript $\mathrm{CPI}$ identifies the imitation stage, and $\alpha_{\min}$ sets a lower bound on the penalty weight. Since $q_t\in[0,1)$ and $\bar H_t\in[0,1]$, the weight lies in $[\alpha_{\min},1]$. Large representation changes and high entropy jointly relax the penalty, whereas low entropy or small changes retain a stronger constraint. We compute both $q_t$ and $\bar H_t$ from the current policy $\pi_\theta$ during training. The initial checkpoint fixes the whitening statistics and the valid expert windows. The exemption reduces the penalty on potential planning transitions without actively increasing curvature.

\paragraph{Prediction-loss-weighted imitation objective}
Each expert action $a_t$ contributes its token-mean cross-entropy once, even when it appears in several overlapping windows. Within each stride-one window $(a_{t-2},a_{t-1},a_t)$, we detach the first two states. We differentiate $\alpha_t^{\mathrm{CPI}}$ through both the final state in $q_t$ and the predictive distribution of $a_t$ in $\bar H_t$. The cross-entropy loss $\ell_t^{\mathrm{CE}}$ anchors the token distribution to the expert action. The small curvature coefficient $\lambda_g^{\mathrm{CPI}}$ halves each epoch, and the floor $\alpha_{\min}=0.1$ limits how much increasing entropy or displacement can reduce the penalty.
\begin{equation}
\begin{aligned}
\ell_t^{\mathrm{CE}}(\theta)&=-\frac1{n_t}\sum_{i=1}^{n_t}
\log\pi_\theta(y_{ti}\mid x,\tau_{<t},y_{t,<i}),\\[4pt]
\omega_t&=\sg\!\left[\exp\!\left(-\ell_t^{\mathrm{CE}}(\theta)\right)\right].
\end{aligned}\label{eq:cpi-readiness}
\end{equation}
Here $\ell_t^{\mathrm{CE}}$ is the mean cross-entropy over the $n_t$ expert tokens $y_{ti}$ of $a_t$. The readiness weight $\omega_t$ weakens the curvature constraint when prediction loss is high and strengthens it as the model learns the action. The operator $\sg$ stops gradients through $\omega_t$, preventing the model from reducing the curvature penalty by increasing prediction loss to lower this weight.

We add the curvature penalty only for valid three-action windows ending at $t\in\mathcal V_0(\tau)$, where $3\le t\le T$. The resulting loss is
\begin{equation}
\mathcal L_{\mathrm{CPI},t}
=\ell_t^{\mathrm{CE}}
+\lambda_g^{\mathrm{CPI}}\omega_t\alpha_t^{\mathrm{CPI}}c_t^\theta.
\label{eq:cpi}
\end{equation}
The initial actions $a_1,a_2$ receive only $\ell_t^{\mathrm{CE}}$, as does any other action that does not end a valid window ($t\notin\mathcal V_0(\tau)$). We average the action losses over each expert trajectory and update the policy once per trajectory.

Theorem~S1 in the supplementary material shows how bounded weighted curvature controls cumulative directional drift $\|d_b-d_a\|_2^2$ across consecutive valid CPI windows and within non-exempt FPR blocks. Here $d_j=v_j^\theta/\|v_j^\theta\|_2$, and the bound assumes displacement lengths bounded away from zero.

\subsection{Stage II: Feedback-guided planning refinement}\label{sec:fpr}
Following prior work on process supervision~\citep{prm}, FPR learns from the policy's own interactions using task rewards and step-level feedback from a task-specific process reward model (PRM). We train the PRM for Shopping and Travel to assess whether an action respects known constraints, acquires useful information, or resolves an existing conflict, given the task, preceding interaction history, and observed action result. The PRM draws corrections from the same training cases as the CPI policy $\pi_\theta^{\mathrm{CPI}}$ that initializes FPR. It uses the shared Shopping corrections and pairs rejected Travel actions with expert corrections. The PRM assesses action quality independently of curvature. The trained PRM remains frozen throughout FPR. High curvature indicates a pronounced change in the direction of planning representations, while the PRM score assesses whether the associated action advances the task. A pronounced turn with a high score may represent a useful plan adjustment and is therefore exempted from the curvature penalty. A pronounced turn with a low score lacks positive feedback supporting the adjustment, so FPR retains the penalty to discourage changes that may depart from the task goal. Small turns remain subject to the ordinary curvature constraint. FPR uses the fixed representation space defined in Section~\ref{sec:geometry} and a frozen copy of $\pi_\theta^{\mathrm{CPI}}$ as its Kullback--Leibler (KL) reference to limit excessive changes in action probabilities.

\paragraph{Feedback-based curvature exemptions}
At each iteration, we snapshot the current policy $\pi_\theta$ as $\pi_{\mathrm{old}}$ and use this snapshot to collect interaction trajectories. As soon as $a_t$ supplies the third action representation, we can compute rollout curvature $\widehat c_t=c_t^{\theta_{\mathrm{old}}}$ using the snapshot parameters $\theta_{\mathrm{old}}$ and the fixed $\mu,W$. The turn lies at $t-1$. Given the task, preceding history, final action $a_t$ of the window and resulting observation $o_t$, the frozen PRM returns a step score $r_{\mathrm{PRM},t}\in[0,1]$. Higher scores indicate better actions.

Let $\tau_c$ denote the threshold for pronounced turns and $\tau_p$ the threshold for high-quality actions. For a window ending at $a_t$ with $3\le t\le T$, the binary exemption gate is
\begin{equation}
e_t^{\mathrm{FPR}}=\mathbf 1[\widehat c_t>\tau_c]\,
\mathbf 1[r_{\mathrm{PRM},t}\ge\tau_p].
\label{eq:fpr-gate}
\end{equation}
The two conditions answer different questions: curvature indicates how sharply the representation changes, whereas the PRM assesses whether the associated action advances the plan. A large turn with a high score is exempted; a large turn with a low score remains penalized. A small turn retains the ordinary curvature constraint, even when its action receives a high score. Thus useful routine actions do not automatically escape regularization, and large deviations do not justify their own exemption. For example, switching to an earlier train after discovering a hotel check-in conflict may produce a large representational turn. If the PRM scores this correction highly, it is exempted. A large turn toward another train that still misses check-in remains penalized when the PRM score is low.

We recompute $c_t^\theta$ under the current policy $\pi_\theta$ on the sampled prefixes. The geometric loss for trajectory $\tau$ is
\begin{equation}
\mathcal L_{\mathrm{geom}}^{\mathrm{FPR}}(\theta;\tau)=
\frac{\sum_{t=3}^{T}(1-e_t^{\mathrm{FPR}})c_t^\theta}{\max(1,T-2)}.\label{eq:geo}
\end{equation}
Exempted windows remain included in the denominator, so an exemption removes its penalty without increasing the weight of the remaining terms. Trajectories with fewer than three actions receive zero geometric loss. Gradients pass through the current curvature $c_t^\theta$, but not through the threshold decisions or the frozen PRM.

For a fixed trajectory with $T\ge3$, Theorem~S2 in the supplementary material bounds the effect of misclassifying $H$ of the $n=T-2$ exemption gates. With the fixed denominator in Eq.~\eqref{eq:geo}, the geometric loss changes by at most $2H/n$ and its gradient with respect to the whitened states changes by at most $\sqrt{6}H/(n\delta)$ in Frobenius norm.

\begin{algorithm}[t]
\caption{PACE training for long-horizon planning}
\label{alg:ecsr}
\small\raggedright
\algrenewcommand{\algorithmicindent}{1.25em}
\algrenewcommand{\alglinenumber}[1]{\scriptsize\color{black!55}#1:}
\renewcommand{\algorithmicrequire}{\textbf{Input:}}
\renewcommand{\algorithmicensure}{\textbf{Output:}}
\begin{algorithmic}[1]
\Require Initial policy $\pi_\theta^0$ with parameters $\theta_0$, expert data $\mathcal D$, training tasks and environment, frozen PRM, hyperparameters
\Ensure Trained planning policy $\pi_\theta^{\mathrm{FPR}}$
\State Keep $\pi_\theta^0$ fixed and initialize $\theta\gets\theta_0$
\State Calibrate and fix $\mu,W$ using $\pi_\theta^0$ (Section~\ref{sec:geometry})
\State Cache valid endpoints $\mathcal V_0$ for $\mathcal D$ using $\pi_\theta^0$
\Statex \rule{0pt}{2.5ex}\textbf{Stage I: CPI}
\For{each trajectory $\tau$ in $\mathcal D$, shuffled each epoch}
    \State Count $\ell_t^{\mathrm{CE}}$ once per action, including $a_1,a_2$ and all other $t\notin\mathcal V_0(\tau)$
    \For{each $t\in\mathcal V_0(\tau)$, $3\le t\le T$}
        \State Detach the first two states in $(a_{t-2},a_{t-1},a_t)$
        \State Compute $\alpha_t^{\mathrm{CPI}}$ from $q_t,\bar H_t$ by Eq.~\eqref{eq:cpi-weight} and the detached readiness weight $\omega_t$ by Eq.~\eqref{eq:cpi-readiness}
        \State Add the curvature term in Eq.~\eqref{eq:cpi} to the loss for $a_t$
    \EndFor
    \State Update $\theta$ using the mean loss over all $T$ actions
\EndFor
\State Save $\pi_\theta^{\mathrm{CPI}}\gets\pi_\theta$ as the frozen KL reference
\Statex \rule{0pt}{2.5ex}\textbf{Stage II: FPR}
\For{each rollout iteration}
    \State Set $\pi_{\mathrm{old}}\gets\pi_\theta$ and select the next training case
    \State Collect $G$ trajectories for this case with $\pi_{\mathrm{old}}$
    \State Score each $a_t$ with the frozen PRM after observing $o_t$ and combine rewards using Eq.~\eqref{eq:fpr-reward}
    \State Compute group advantages $A_i$ from the combined rewards
    \State Form all windows ending at $t=3,\ldots,T$
    \State Compute $\widehat c_t$ under $\pi_{\mathrm{old}}$ and use $r_{\mathrm{PRM},t}$ to set $e_t^{\mathrm{FPR}}$ by Eq.~\eqref{eq:fpr-gate}
    \For{each optimization step on the collected batch}
        \State Hold trajectories, advantages, PRM scores, and gates fixed
        \State Recompute $c_t^\theta$ and token probabilities under $\pi_\theta$ on the sampled prefixes
        \State Update $\theta$ using $\mathcal L_{\mathrm{FPR}}$ in Eq.~\eqref{eq:rl}, differentiating current representations
    \EndFor
\EndFor
\State Set $\pi_\theta^{\mathrm{FPR}}\gets\pi_\theta$
\State \Return $\pi_\theta^{\mathrm{FPR}}$ for deployment
\end{algorithmic}
\end{algorithm}

\paragraph{Joint optimization}
For each task, FPR samples $G$ interaction trajectories from the collection policy $\pi_{\mathrm{old}}$. Let $\tau_i$ denote the $i$th sampled trajectory. Rewards reflect task completion, partial progress, and process quality. $R_{\rm task}\in\{0,1\}$ indicates task success. $R_{\rm partial}\in[0,1]$ is the fraction of required items matched in Shopping or checks satisfied in Travel. $R_{\rm PRM}\in[0,1]$ averages the PRM positive-class probabilities over the trajectory. With $\beta$ controlling the contribution of process feedback, the combined reward is
\begin{equation}
\begin{aligned}
R(\tau_i)={}&R_{\rm task}(\tau_i)+R_{\rm partial}(\tau_i)\\
&+\beta R_{\rm PRM}(\tau_i).
\end{aligned}
\label{eq:fpr-reward}
\end{equation}

To convert trajectory rewards into policy update signals, we compute group-normalized advantages using the group reward mean $\bar R$ and population standard deviation $\sigma_R$~\citep{grpo}:
\begin{equation}
A_i=\frac{R(\tau_i)-\bar R}{\sigma_R+\varepsilon_R}.
\end{equation}
Each advantage measures a trajectory's performance relative to the group mean, encouraging generation behavior associated with better outcomes. To control the size of policy updates, we use a clipped policy objective~\citep{ppo} and retain a KL constraint relative to the frozen CPI policy $\pi_\theta^{\mathrm{CPI}}$. Let $N_i$ be the number of generated tokens in $\tau_i$, and let $p_{ij}$ be the history preceding generated token $y_{ij}$. The probability ratio $r_{ij}=\pi_\theta(y_{ij}\mid p_{ij})/\pi_{\mathrm{old}}(y_{ij}\mid p_{ij})$ measures how the current policy changes the probability of that token relative to the collection policy. Combining policy learning with curvature regularization gives
\begin{equation}
\begin{aligned}
&\mathcal L_{\mathrm{policy}}=-\frac{1}{G}\sum_{i=1}^{G}\frac{1}{N_i}\sum_{j=1}^{N_i}\\[2pt]
&\quad\times\min\!\bigl\{r_{ij}A_i,\clip(r_{ij},1-\epsilon_p,1+\epsilon_p)A_i\bigr\}
+\beta_{\rm KL}\mathcal K.
\end{aligned}
\end{equation}
\begin{equation}
\mathcal L_{\mathrm{FPR}}=
\frac{\lambda_g^{\mathrm{FPR}}}{G}\sum_{i=1}^{G}
\mathcal L_{\mathrm{geom}}^{\mathrm{FPR}}(\theta;\tau_i)+\mathcal L_{\mathrm{policy}}.
\label{eq:rl}
\end{equation}
Here $\mathcal K$ is the mean KL divergence between the current policy $\pi_\theta$ and the frozen CPI policy $\pi_\theta^{\mathrm{CPI}}$ on the sampled histories. The combined reward guides policy learning through $A_i$, while the auxiliary curvature loss constrains representation turns at nonexempt positions, jointly optimizing task performance and planning continuity.

During training, sampled action and observation sequences, rewards, and advantages remain fixed. The current model recomputes generated-token probabilities and action representations on these sequences, allowing gradients to propagate through the policy and curvature losses, respectively. Environment observation tokens are excluded from the policy loss, and gradients do not pass through sampling or environment execution. We denote the resulting policy by $\pi_\theta^{\mathrm{FPR}}$. Whitening calibration, curvature computation and PRM scoring are confined to training and add no inference overhead.

\section{Experiments}\label{sec:experiments}
Our experiments examine how to reduce unnecessary repeated turns in decision-representation trajectories while preserving necessary plan revisions. We first compare PACE with large-scale models and latent-space reasoning methods using the same backbone on the Shopping and Travel tasks of DeepPlanning, evaluating task success and constraint satisfaction. Building on these comparisons, component ablations, curvature-weight sensitivity analysis, and paired trajectory comparisons examine how curvature regularization affects representation turns and planning performance. We then control the allocation of regularization weights and exemption positions to assess the role of selective constraints, and analyze a plan-repair case following environmental feedback to examine whether the model can make necessary local adjustments while maintaining a smooth overall trajectory.

\subsection{Experimental setup}
\subsubsection{Dataset}
We evaluate long-horizon planning on the Shopping and Travel tasks of DeepPlanning~\citep{deepplanning}, constructing task-specific expert trajectories for imitation training and evaluating on held-out test cases. In Shopping, the input specifies the user's shopping needs and purchase constraints, and the model must retrieve product and discount information to produce a combination of products and coupons that meets these requirements. In Travel, the input specifies the user's travel needs and constraints, and the model must query information such as transportation and accommodation to produce a complete itinerary. Shopping includes constraints that can be checked for individual products, whereas Travel requires transportation, accommodation, and activity arrangements to jointly satisfy constraints spanning the entire itinerary. These tasks allow us to examine the effects of curvature constraints on item-by-item selection and coordination across planning steps. For each Travel case, the official evaluator~\citep{deepplanningcode} averages eight equally weighted binary commonsense dimensions (CS Score) and scores personalized constraints jointly (PS Score). Each dimension and the personalized set score one only if at least one check applies and all applicable checks pass. We average each score across cases and report their mean as Comp Score. A Travel case therefore succeeds only when all commonsense and personalized constraints are satisfied. Shopping Match Score is the fraction of required products and coupons matched across cases, while task success requires all required items to match and an accepted completion action (DONE). Case Acc. is the fraction of successful cases in each task, and Avg Acc. averages the two task success rates equally. We report leaderboard scores~\citep{deepplanningleaderboard} as published to two decimal places and round local averages half up using the displayed percentages.

\subsubsection{Baselines}
We compare PACE with closed-source models, open-weight models, and latent-space reasoning methods in Table~\ref{tab:main}. The closed-source models include Claude-4.6-Opus~\citep{claudeopus46} (max setting), GPT-6 sol~\citep{gpt6sol}, GPT-5.6 sol~\citep{gpt56sol}, Gemini-3-Pro-Preview~\citep{gemini3pro}, and o4-mini~\citep{o4mini}. The open-weight models include DeepSeek-V3.2~\citep{deepseekv32}, Qwen3.8-max~\citep{qwen38,qwen38weights}, Qwen3.8-27B~\citep{qwen3827bcard}, and GLM-4.7-Flash~\citep{glm47flash}. DeepSeek-V3.2 and Qwen3.8-max are evaluated in both thinking and non-thinking modes, while Qwen3.8-27B and GLM-4.7-Flash provide performance references before task-specific training. We adapt Implicit CoT~\citep{implicitcot}, Coconut~\citep{coconut}, and ALAR~\citep{alar} to the same Qwen3.8-27B backbone and expert trajectories as PACE. These methods respectively distill explicit reasoning into hidden states, propagate continuous latent thoughts, and adaptively select latent or explicit agentic reasoning. All three encode per-step reasoning summaries in latent representations while retaining explicit tool actions across turns. We preserve each method's training paradigm, using single-stage distillation for Implicit CoT, single-stage supervised training for Coconut, and two-stage training with interactive RL refinement for ALAR. Params. denotes published total backbone size, and NR indicates that the parameter count is not publicly reported. Results for Claude-4.6-Opus (max), Gemini-3-Pro-Preview, o4-mini, and DeepSeek-V3.2 in both thinking and non-thinking modes are taken from the official DeepPlanning leaderboard~\citep{deepplanningleaderboard}.

\subsubsection{Process reward model}
For each task, we fine-tune Qwen2.5-7B-Instruct~\citep{qwen257binstruct} as a binary step classifier. For the same prompt, we label a rejected action with its failure reason as negative and the corrected action with its observation as positive. We shuffle the labeled training cases with seed 42 and reserve approximately 10\% for validation, keeping all steps from each case together.

We train the classification head and rank-16 LoRA adapters for two epochs with AdamW at a learning rate of $2\times10^{-5}$. We accumulate gradients over up to eight examples per update and truncate inputs from the left at 8,192 tokens. We freeze the checkpoint with the lowest mean validation loss and use its positive-class probability for FPR rewards and exemptions.

\subsubsection{Hyperparameters}
Both stages use LoRA ($r=16$) with AdamW and set $\epsilon=\delta=\varepsilon_n=\varepsilon_R=\xi=10^{-6}$ wherever applicable. Starting from the values in Table~\ref{tab:hyperparameters}, CPI halves $\lambda_g^{\mathrm{CPI}}$ after each epoch while FPR keeps $\lambda_g^{\mathrm{FPR}}$ at $0.01$.

\begin{table}[!htbp]\centering\footnotesize
\caption{Core training hyperparameters.}\label{tab:hyperparameters}
\setlength{\tabcolsep}{4pt}
\renewcommand{\arraystretch}{1.08}
\begin{tabularx}{\linewidth}{@{}X p{0.12\linewidth} >{\centering\arraybackslash}p{0.10\linewidth} >{\centering\arraybackslash}p{0.10\linewidth}@{}}\toprule
\textbf{Hyperparameter} & \textbf{Symbol} & \textbf{CPI} & \textbf{FPR}\\\midrule
Initial learning rate & $\eta_{\rm lr}$ & $10^{-4}$ & $10^{-6}$\\
Training epochs & $E$ & 5 & 2\\
Rollout group size & $G$ & --- & 8\\
Initial curvature coefficient & $\lambda_g$ & 0.01 & 0.01\\
Minimum soft exemption weight & $\alpha_{\min}$ & 0.1 & ---\\
Curvature gate threshold & $\tau_c$ & --- & 0.5\\
PRM quality threshold & $\tau_p$ & --- & 0.8\\
Process-reward weight & $\beta$ & --- & 0.1\\
Covariance shrinkage & $\rho$ & 0.1 & 0.1\\
Policy clipping parameter & $\epsilon_p$ & --- & 0.2\\
KL penalty weight & $\beta_{\rm KL}$ & --- & 0.001\\\bottomrule
\end{tabularx}
\end{table}

\subsection{Overall planning performance}\label{sec:system-comparison}
Table~\ref{tab:main} compares PACE with closed-source models~\citep{claudeopus46,gpt6sol,gpt56sol,gemini3pro,o4mini}, open-weight models~\citep{deepseekv32,qwen38,qwen3827bcard,glm47flash}, and latent-space reasoning methods~\citep{implicitcot,coconut,alar}. The untrained backbones, Qwen3.8-27B and GLM-4.7-Flash, provide reference scores before task-specific training. PACE and the three latent-space methods use the same Qwen3.8-27B backbone, allowing us to compare different approaches to shaping intermediate reasoning. The closed-source and larger open-weight models provide broader performance references, while the subsequent component ablations separate the effects of curvature regularization and selective exemptions.

\begin{table*}[!t]\centering\small
\caption{DeepPlanning comparison across model and method families. \textbf{Bold} and \underline{underline} denote the best and second-best displayed values per metric across all groups.}\label{tab:main}
\setlength{\tabcolsep}{3pt}
\renewcommand{\arraystretch}{1.12}
\begin{tabularx}{\linewidth}{@{}Xcrrrrrrr@{}}\toprule
& & & \multicolumn{4}{c}{\textbf{Travel}} & \multicolumn{2}{c}{\textbf{Shopping}}\\
\cmidrule(lr){4-7}\cmidrule(l){8-9}
\textbf{Model / method} & \textbf{Params.} & \textbf{Avg Acc.} & \textbf{CS} & \textbf{PS} & \textbf{Comp} & \textbf{Case} & \textbf{Match} & \textbf{Case}\\
& & (\%) & Score & Score & Score & Acc. (\%) & Score & Acc. (\%)\\\midrule
\multicolumn{9}{@{}l}{\textbf{\textit{Closed-source large models}}}\\
\modelicon{\includegraphics{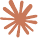}}Claude-4.6-Opus & NR & \underline{58.85} & 86.10 & \textbf{80.30} & \textbf{83.20} & \textbf{61.50} & \textbf{85.30} & 56.20\\
\modelicon{\includegraphics{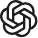}}GPT-6 sol & NR & 50.00 & 82.29 & \underline{79.17} & \underline{80.73} & \underline{45.83} & 55.66 & 54.17\\
\modelicon{\includegraphics{figures/model-icons/openai.pdf}}GPT-5.6 sol & NR & 39.59 & 91.15 & 50.00 & 70.58 & 29.17 & 54.72 & 50.00\\
\modelicon{\includegraphics{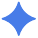}}Gemini-3-Pro-Preview & NR & 27.35 & 58.40 & 25.10 & 41.80 & 0.70 & 83.40 & 54.00\\
\modelicon{\includegraphics{figures/model-icons/openai.pdf}}o4-mini & NR & 13.65 & 58.00 & 36.60 & 47.20 & 3.00 & 62.50 & 24.30\\
\midrule
\multicolumn{9}{@{}l}{\textbf{\textit{Open-weight models}}}\\
\modelicon{\includegraphics{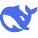}}DeepSeek-V3.2 (w/ thinking) & 671B & 27.35 & 47.40 & 35.00 & 41.20 & 0.70 & \underline{84.00} & 54.00\\
\modelicon{\includegraphics{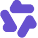}}Qwen3.8-max (w/ thinking) & 2.4T & 22.50 & 85.00 & 40.00 & 62.50 & 20.00 & 43.40 & 25.00\\
\modelicon{\includegraphics{figures/model-icons/deepseek.pdf}}DeepSeek-V3.2 (w/o thinking) & 671B & 19.00 & 37.40 & 12.10 & 24.70 & 0.00 & 76.00 & 38.00\\
\modelicon{\includegraphics{figures/model-icons/qwen.pdf}}Qwen3.8-27B & 27B & 16.67 & 19.79 & 0.00 & 9.90 & 0.00 & 48.11 & 33.33\\
\modelicon{\includegraphics{figures/model-icons/qwen.pdf}}Qwen3.8-max (w/o thinking) & 2.4T & 16.67 & 0.00 & 0.00 & 0.00 & 0.00 & 50.94 & 33.33\\
\modelicon{\includegraphics{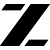}}GLM-4.7-Flash & 30B & 12.50 & 28.13 & 0.00 & 14.07 & 0.00 & 34.91 & 25.00\\
\midrule
\multicolumn{9}{@{}l}{\textbf{\textit{Latent-space reasoning methods}}}\\ \multicolumn{9}{@{}l}{\footnotesize Backbone: Qwen3.8-27B}\\
ALAR~\citep{alar} & 27B & 57.09 & 90.10 & 64.58 & 77.34 & 37.50 & 81.13 & \underline{76.67}\\
Coconut~\citep{coconut} & 27B & 54.59 & \textbf{92.19} & 58.33 & 75.26 & 37.50 & 78.30 & 71.67\\
Implicit CoT~\citep{implicitcot} & 27B & 50.00 & 87.50 & 52.08 & 69.79 & 29.17 & 77.36 & 70.83\\\midrule
\multicolumn{9}{@{}l}{\textbf{\textit{Our method}}}\\
\rowcolor{oursrow}
PACE + Qwen3.8-27B & 27B & \textbf{60.00} & \underline{91.67} & 62.50 & 77.09 & 41.67 & 80.19 & \textbf{78.33}\\
\rowcolor{oursrow}
PACE + GLM-4.7-Flash & 30B & 31.25 & 89.06 & 20.83 & 54.95 & 20.83 & 62.00 & 41.67\\\bottomrule
\end{tabularx}\end{table*}

PACE achieves the highest average task success of 60.00\% with a 27B-parameter backbone, compared with 58.85\% for Claude-4.6-Opus and 16.67\% for the untrained Qwen3.8-27B backbone. It also outperforms the same-backbone latent-space methods, whose average success ranges from 50.00\% to 57.09\%. Comparisons with two-stage ALAR (Table~\ref{tab:main}) and the matched two-stage \emph{w/o curvature} ablation (Table~\ref{tab:observed-ablation}) help isolate the gains from curvature regularization and selective exemptions beyond RL refinement alone. On Shopping, PACE achieves the highest success rate of 78.33\%, exceeding Claude by 22.13 percentage points despite a lower Match Score of 80.19 versus 85.30. This distinction reflects the importance of satisfying all requirements within each case, beyond matching individual items across cases. On Travel, PACE with Qwen3.8-27B achieves 41.67\% case accuracy and a CS Score of 91.67\%. Claude and GPT-6 sol attain higher Travel case accuracy. \par Across Travel and Shopping, PACE with GLM-4.7-Flash achieves 31.25\% average case accuracy, compared with 60.00\% for PACE with Qwen3.8-27B and 12.50\% for the untrained GLM-4.7-Flash backbone. Its Travel CS Score reaches 89.06\%, close to the 91.15\% of GPT-5.6 sol, and its average case accuracy exceeds the 22.50\% reported for Qwen3.8-max with thinking. The improvement over the untrained GLM-4.7-Flash backbone supports the applicability of PACE across backbones and illustrates the potential of smaller models to compete with substantially larger systems on selected planning metrics.

\subsection{Ablation studies on curvature regularization}\label{sec:curvature-ablation}
\begin{figure}[!htbp]
\centering
\includegraphics[width=\linewidth]{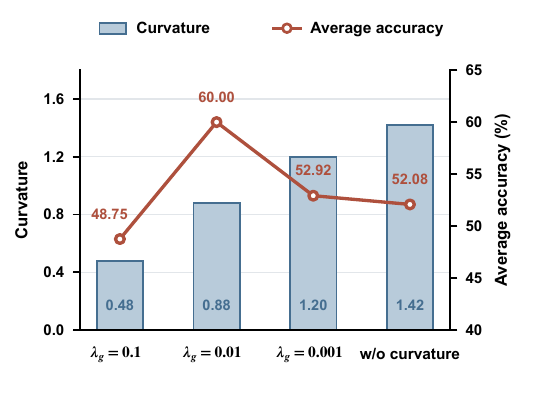}
\caption{Curvature weight sensitivity. Bars show mean curvature (left axis) and the line shows average accuracy (right axis). The \emph{w/o curvature} condition omits both geometric losses.}
\label{fig:lambda-sensitivity}
\end{figure}

The \emph{Curvature} column in Tables~\ref{tab:observed-ablation} and~\ref{tab:exemption-signals} and the bars in Fig.~\ref{fig:lambda-sensitivity} report the mean unweighted curvature $c_t^\theta$ across held-out Shopping and Travel trajectories computed in the fixed whitened space by Eq.~\eqref{eq:turn}, before CPI weighting or FPR exemptions.

\begin{table*}[!t]\centering\small
\caption{Curvature and exemption ablations on DeepPlanning with Qwen3.8-27B. \textbf{Bold} and \underline{underline} indicate the highest and second-highest task scores, and the lowest and second-lowest curvature values, respectively (ties included).}\label{tab:observed-ablation}
\setlength{\tabcolsep}{3pt}
\renewcommand{\arraystretch}{1.12}
\begin{tabularx}{\linewidth}{@{}Xrrrrrrrr@{}}\toprule
& & & \multicolumn{4}{c}{\textbf{Travel}} & \multicolumn{2}{c}{\textbf{Shopping}}\\
\cmidrule(lr){4-7}\cmidrule(l){8-9}
\textbf{Configuration} & \mbox{\textbf{Curvature}~$\downarrow$} & \textbf{Avg Acc.} & \textbf{CS} & \textbf{PS} & \textbf{Comp} & \textbf{Case} & \textbf{Match} & \textbf{Case}\\
& & (\%) & Score & Score & Score & Acc. (\%) & Score & Acc. (\%)\\\midrule
SFT only (Stage I w/o curvature) & 1.46 & 47.50 & 83.33 & 50.00 & 66.67 & 29.17 & 73.58 & 65.83\\
CPI only (Stage I) & 1.03 & 51.25 & 88.02 & 52.08 & 70.05 & 33.33 & 75.85 & 69.17\\
\midrule
w/o curvature & 1.42 & 52.08 & 86.98 & 54.17 & 70.58 & 33.33 & 76.42 & 70.83\\
w/o exemptions & \textbf{0.66} & 53.33 & 89.06 & 52.08 & 70.57 & 33.33 & 77.31 & 73.33\\
w/o FPR exemption & \underline{0.79} & 56.25 & \textbf{92.19} & 58.33 & 75.26 & \underline{37.50} & 79.12 & 75.00\\
w/o CPI exemption & 0.85 & \underline{59.17} & 90.63 & \underline{60.42} & \underline{75.53} & \textbf{41.67} & \underline{79.63} & \underline{76.67}\\
\midrule
\rowcolor{oursrow}Full PACE & 0.88 & \textbf{60.00} & \underline{91.67} & \textbf{62.50} & \textbf{77.09} & \textbf{41.67} & \textbf{80.19} & \textbf{78.33}\\\bottomrule
\end{tabularx}
\end{table*}

\subsubsection{Component ablations}\label{sec:regularization-evidence}
Table~\ref{tab:observed-ablation} compares two Stage-I-only and five two-stage configurations. In Stage~I, switching from SFT only to CPI only reduces mean curvature from 1.46 to 1.03 and raises average task success by 3.75 percentage points, from 47.50\% to 51.25\%. This approaches the two-stage \emph{w/o curvature} result (52.08\%, curvature 1.42). Adding curvature regularization without exemptions (\emph{w/o exemptions}) raises success to 53.33\% and reduces curvature to 0.66. Combining CPI and FPR in Full PACE yields 60.00\% success, a gain of 12.50 points over SFT only, compared with 3.75 points for CPI alone and 4.58 points for unregularized Stage~II refinement alone. Section~\ref{sec:exemption-evidence} examines the four exemption combinations.

\begin{figure*}[!t]
\centering
\includegraphics[width=\textwidth]{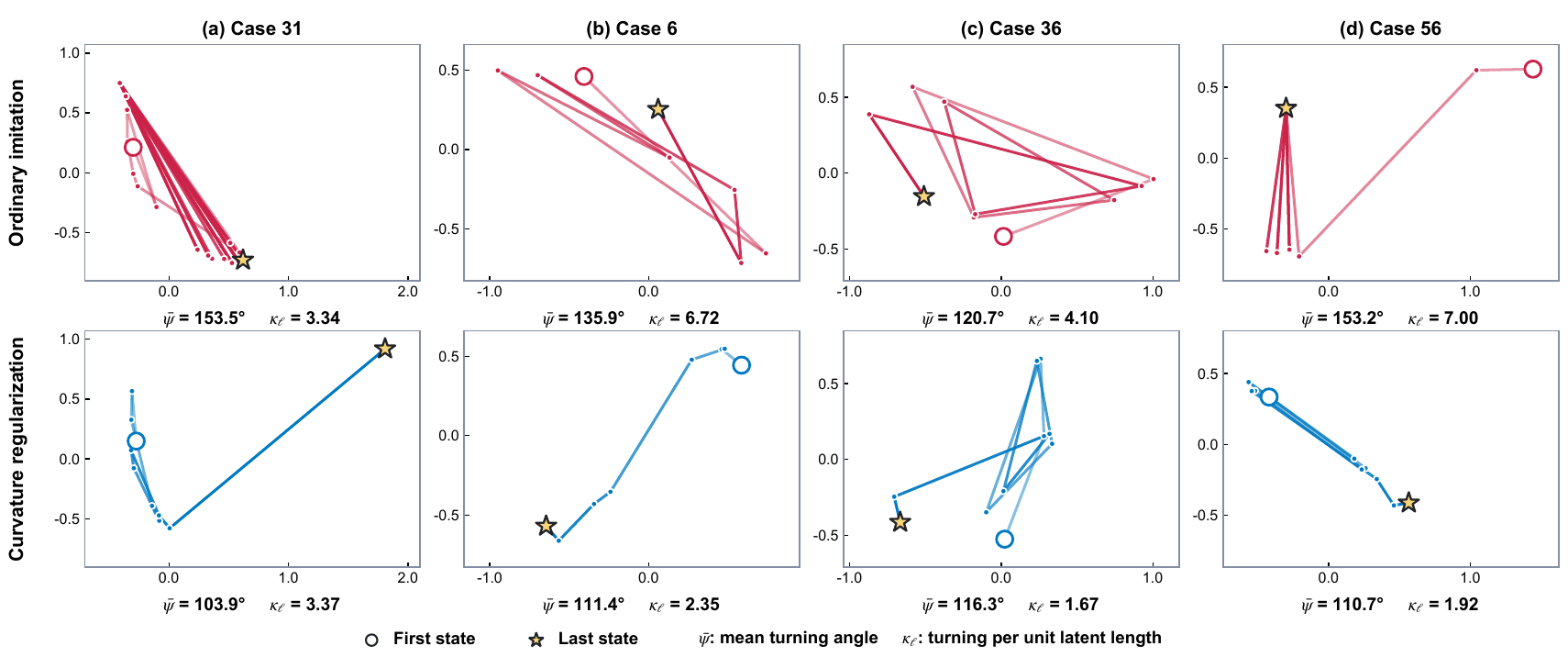}
\caption{Travel trajectories under ordinary imitation (top) and curvature regularization (bottom). Each pair shares a PCA plane. Darker segments indicate later decisions. Circles and stars mark the first and last displayed states. We compute mean turning angle $\bar{\psi}$ and turning per unit length $\kappa_\ell$ in the $L_2$-normalized hidden space before projection.}
\label{fig:paired-pca}
\end{figure*}

\subsubsection{Curvature weight sensitivity}
Figure~\ref{fig:lambda-sensitivity} shows average success of 48.75\%, 60.00\%, and 52.92\% for initial $\lambda_g$ values of $0.1$, $0.01$, and $0.001$, respectively, versus 52.08\% for \emph{w/o curvature}. Mean curvature falls from 1.42 without regularization to 1.20 at $0.001$ and 0.48 at $0.1$, yet the strongest penalty gives the lowest success. We therefore initialize both stages at $0.01$.

\subsubsection{Planning trajectory analysis}
\begin{figure*}[!t]
\centering
\vspace*{6pt}
\includegraphics[width=0.98\textwidth]{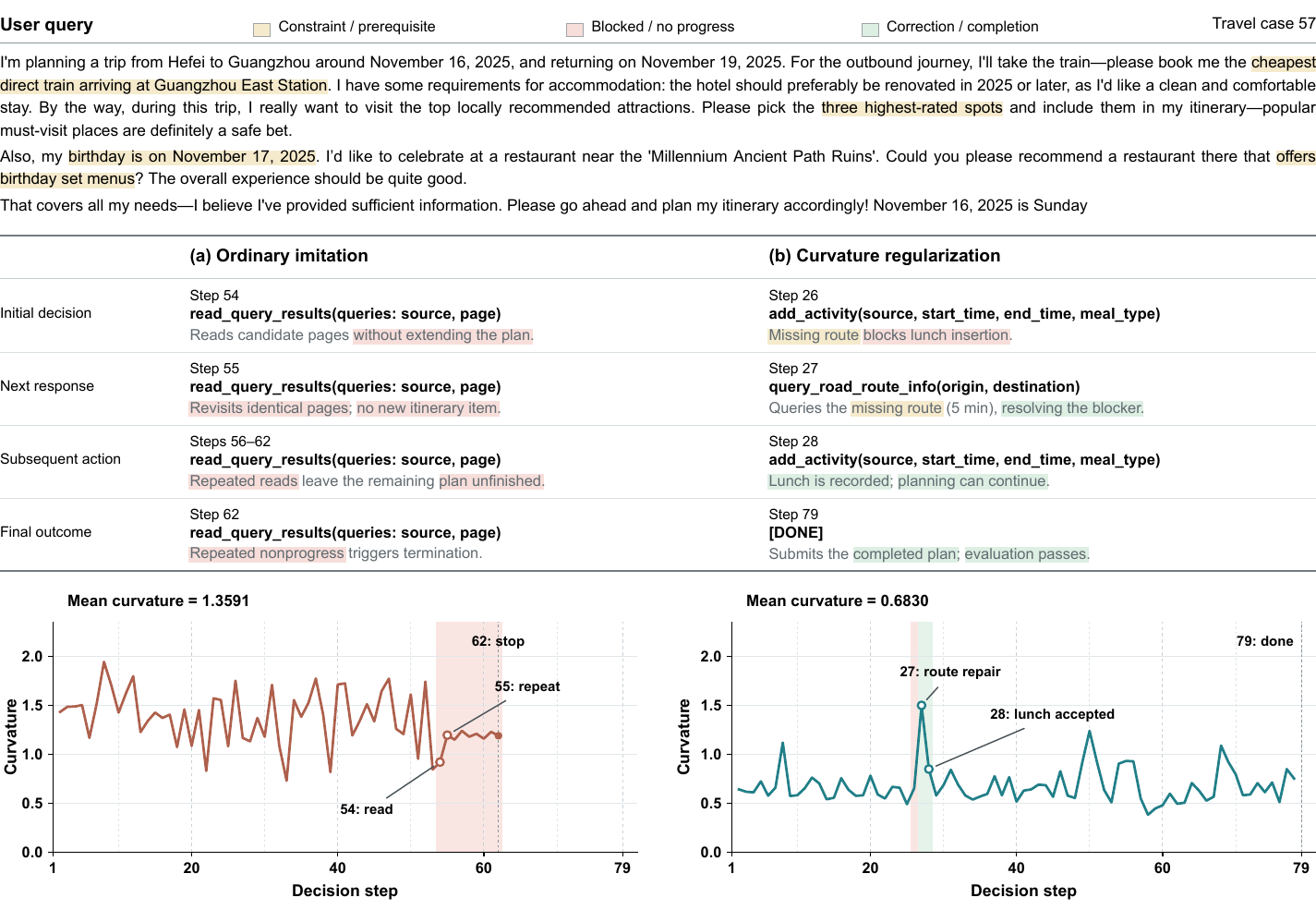}
\caption{Travel case 57 under ordinary imitation (a) and fixed curvature regularization (b). Shaded bands link actions to turning curves. The actions are recorded. The tail of (a) and the curve in (b), including the peak marking the route repair at step 27, are shown.}
\label{fig:behavioral-case}
\end{figure*}

Figure~\ref{fig:paired-pca} compares ordinary imitation and curvature regularization on matched Travel tasks. The PCA plots and turning diagnostics in Figs.~\ref{fig:paired-pca}--\ref{fig:behavioral-case} and S1--S6 use $L_2$-normalized final-layer states at the last prompt token before each action. This checkpoint-independent normalization lets us assess geometry without the initial policy's whitening matrix $W$, complementing the fixed whitened space used for optimization.

We compute mean turning angle and turning per unit length before projecting each pair onto a shared two-dimensional PCA plane. Let $s_j$ denote the distance between normalized states $j$ and $j+1$. For the window ending at $t$, let $\psi_t$ be the angle in radians between displacements $t-2$ and $t-1$ in this diagnostic space. Let $\mathcal J$ contain the endpoints $3\le t\le T$ for which both lengths exceed $10^{-6}$. The metrics are
\begin{equation}
\bar{\psi}=\frac{180}{\pi|\mathcal J|}\sum_{t\in\mathcal J}\psi_t,
\quad
\kappa_\ell=\frac{\sum_{t\in\mathcal J}\psi_t}{\sum_{t\in\mathcal J}(s_{t-2}+s_{t-1})/2}.
\label{eq:trajectory-diagnostics}
\end{equation}
Under ordinary imitation, trajectories frequently reverse direction. With curvature regularization, the selected trajectories show fewer reversals and crossings while retaining local turns. Across the four paired panels, mean turning angles range from $120.7^\circ$ to $153.5^\circ$ under ordinary imitation and from $103.9^\circ$ to $116.3^\circ$ under curvature regularization. These windows illustrate local geometry. The component ablations separately assess task success.

\begin{table*}[!t]\centering\small
\caption{Exemption signal ablations. The two default variants share the Full PACE results reported in the last row. Bold and underline mark the best and second-best distinct values per column, with ties resolved in favor of Full PACE.}\label{tab:exemption-signals}
\setlength{\tabcolsep}{3pt}
\renewcommand{\arraystretch}{1.12}
\begin{tabularx}{\linewidth}{@{}Xrrrrrrrr@{}}\toprule
& & & \multicolumn{4}{c}{\textbf{Travel}} & \multicolumn{2}{c}{\textbf{Shopping}}\\
\cmidrule(lr){4-7}\cmidrule(l){8-9}
\textbf{Method / Variant} & \textbf{Curvature} & \textbf{Avg Acc.} & \textbf{CS} & \textbf{PS} & \textbf{Comp} & \textbf{Case} & \textbf{Match} & \textbf{Case}\\
& $\downarrow$ & (\%) & Score & Score & Score & Acc. (\%) & Score & Acc. (\%)\\\midrule
w/o curvature & 1.42 & 52.08 & 86.98 & 54.17 & 70.58 & 33.33 & 76.42 & 70.83\\
\midrule
\multicolumn{9}{@{}l}{\textbf{CPI}}\\
\quad w/ Entropy, w/o State & 0.96 & \underline{58.75} & 90.63 & \underline{60.42} & 75.53 & 41.67 & 79.41 & 75.83\\
\quad w/ Entropy, w/ State & \multicolumn{8}{c}{\emph{Same as Full PACE (last row)}}\\
\quad w/ Confidence, w/o State & 1.02 & 57.50 & 91.15 & 58.33 & 74.74 & \underline{37.50} & 79.08 & 77.50\\
\quad w/ Confidence, w/ State & 0.92 & 58.75 & \textbf{92.19} & 60.42 & \underline{76.31} & 37.50 & \textbf{81.02} & \textbf{80.00}\\
\midrule
\multicolumn{9}{@{}l}{\textbf{FPR}}\\
\quad w/ Step feedback, w/o Curvature & 0.99 & 57.92 & 90.10 & 62.50 & 76.30 & 41.67 & 79.03 & 74.17\\
\quad w/ Step feedback, w/ Curvature & \multicolumn{8}{c}{\emph{Same as Full PACE (last row)}}\\
\quad w/ Outcome feedback, w/o Curvature & 1.07 & 56.25 & 89.58 & 58.33 & 73.96 & 37.50 & 78.64 & 75.00\\
\quad w/ Outcome feedback, w/ Curvature & \textbf{0.86} & 57.50 & 92.19 & 58.33 & 75.26 & 37.50 & 79.85 & 77.50\\
\midrule
\rowcolor{oursrow}Full PACE & \underline{0.88} & \textbf{60.00} & \underline{91.67} & \textbf{62.50} & \textbf{77.09} & \textbf{41.67} & \underline{80.19} & \underline{78.33}\\
\bottomrule
\end{tabularx}
\par\smallskip
\begin{minipage}{\linewidth}\footnotesize
w/ and w/o mean with and without. Entropy and Confidence specify the uncertainty signal; State denotes state-change weighting. Step feedback and Outcome feedback denote PRM step quality and final task success. Curvature denotes the exemption threshold condition, not the curvature loss. Full PACE uses Entropy with State in CPI and Step feedback with Curvature in FPR. Case Acc. reports case-level task success.
\end{minipage}
\end{table*}

\subsubsection{Curvature exemptions}\label{sec:exemption-evidence}
\noindent\textit{Removing and retaining exemptions.}
We use the four curvature-regularized configurations in Table~\ref{tab:observed-ablation}: neither exemption, CPI exemption only, FPR exemption only, and both exemptions (Full PACE). Disabling CPI exemption sets $\alpha_t^{\mathrm{CPI}}=1$ while retaining the readiness weight $\omega_t$ and the curvature loss. Disabling FPR exemption sets $e_t^{\mathrm{FPR}}=0$ while retaining both the curvature loss and the PRM-based reward. The backbone, training data, optimization settings, curvature-coefficient settings, window selection, and loss normalization remain the same across configurations. Each comparison therefore changes only whether the corresponding exemption mechanism is used.

With neither exemption, average task success is 53.33\%; enabling CPI or FPR exemption alone raises it to 56.25\% or 59.17\%, respectively. Enabling both achieves 60.00\%. Conversely, removing CPI exemption from the full method lowers average success by 0.83 percentage points, and removing FPR exemption lowers it by 3.75 points. Mean curvature increases from 0.66 without exemptions to 0.88 with both, while remaining below the value of 1.42 for \emph{w/o curvature}. Together, these comparisons support the contribution of both exemption mechanisms: allowing selected turns can improve planning performance even when it does not minimize average curvature.

\noindent\textit{Exemption signal combinations.}
Table~\ref{tab:exemption-signals} separates signal choice from the condition used to combine signals. In CPI, we compare entropy with confidence, each with or without state-change weighting. Confidence is the mean maximum token probability over the same tokens of $a_t$ used to compute entropy. Its complement replaces $\bar H_t$ in Eq.~\eqref{eq:cpi-weight}, so lower confidence allows more exemption. Removing State sets $q_t=1$, retaining the uncertainty signal, readiness weight, and penalty floor. In FPR, we compare step-level PRM feedback with binary final task success, each with or without the curvature threshold in Eq.~\eqref{eq:fpr-gate}. With outcome feedback, successful trajectories exempt either their high-curvature windows or all valid windows, depending on whether the curvature condition is retained; failed trajectories receive no exemption. Each row changes only the indicated stage, while the other stage and the PRM-based policy reward remain unchanged.

The results in Table~\ref{tab:exemption-signals} favor the default signal combination, which achieves the highest average task success of 60.00\%. In CPI, combining entropy with state-change weighting increases average success from 58.75\% to 60.00\%, suggesting that state changes help identify where uncertainty should relax the curvature penalty. Confidence with state-change weighting yields higher Shopping success than the default combination (80.00\% versus 78.33\%), but lower Travel success (37.50\% versus 41.67\%), resulting in a lower average of 58.75\%. In FPR, retaining the curvature condition alongside step feedback increases average success from 57.92\% to 60.00\%; replacing step feedback with final outcomes lowers it to 57.50\%. This pattern favors using action-level quality feedback to identify useful turns and the curvature condition to restrict exemptions to pronounced directional changes. Notably, outcome feedback with the curvature condition yields slightly lower mean curvature than Full PACE (0.86 versus 0.88), but lower task success. These comparisons suggest that effective exemptions depend on identifying which turns to preserve, rather than simply minimizing average curvature.

\subsubsection{Behavioral repair after environmental feedback}
Figure~\ref{fig:behavioral-case} compares ordinary imitation with fixed curvature regularization on Travel case \texttt{id\_57}, which requires a multi-day Guangzhou itinerary with transport, sightseeing, and birthday-dining constraints. The recorded turning proxy $1-\cos\psi_t$ uses consecutive displacements of $L_2$-normalized pre-action states. The displayed profiles illustrate the action sequence.

Ordinary imitation repeatedly reads the same result pages and stops without completing the itinerary. The regularized policy recovers from a rejected lunch arrangement by querying the missing route from its current location at step 27, recording lunch at step 28, and ultimately completing the task. The action record establishes the repair. The peak at step 27 marks the route query. The displayed checkpoint uses fixed curvature regularization without exemptions. Supplementary Figs.~S1--S2 show additional cases.

\FloatBarrier
\section{Discussion}\label{sec:discussion}
The component ablations show why minimizing curvature alone is insufficient. Regularization without exemptions yields the lowest mean curvature, while enabling both exemptions yields higher task success. Figure~\ref{fig:behavioral-case} illustrates a related behavioral distinction. Compared with ordinary imitation, the checkpoint trained with fixed curvature regularization turns less on average in this rollout and still repairs the route at step 27. The peak marks that repair. The checkpoint had no exemption gates.

\paragraph{Shopping and Travel}
On Shopping, 27B PACE achieves 78.33\% case accuracy versus 56.20\% for Claude-4.6-Opus. Checking products and coupons one at a time may reward steady progress with limited backtracking when a choice fails verification. On Travel, PACE trails Claude-4.6-Opus (41.67\% versus 61.50\%). A change to one journey can invalidate bookings or activities on subsequent days. PACE's CS Score of 91.67\% indicates strong performance on individual commonsense checks, yet its PS Score of 62.50\% shows how often it satisfies all personalized requirements together. Coordinating these constraints across days may still depend on the backbone's reasoning capacity.

\paragraph{Limitations}
FPR exemptions rely on a task-specific PRM trained with corrective supervision. Extracting step representations also requires a structured action format with identifiable boundaries. Performance is sensitive to the curvature weight $\lambda_g$ (Fig.~\ref{fig:lambda-sensitivity}). Our evaluation covers only DeepPlanning's Shopping and Travel tasks with 27B--30B open-weight backbones, leaving generalization to other domains, action formats, and model sizes open.

\section{Conclusion}
We introduced PACE to reduce repeated turns in planning-step representations while preserving necessary plan revisions, complementing token prediction and task supervision with a planning-oriented training objective. The framework combines curvature regularization with internal-signal soft exemptions and feedback-based exemptions, encouraging continuity while retaining flexibility for necessary revisions. DeepPlanning comparisons show the highest reported average success among the evaluated systems, while the analyzed regularized trajectories exhibit smaller local turning angles. These results show that promoting continuity in planning representations through curvature constraints while selectively preserving necessary turns helps balance coherent progress with plan revisions and improves long-horizon planning performance.

\bibliographystyle{elsarticle-num}
\bibliography{references}
\end{document}


\maketitle
\section{Scope and notation}
This supplement presents theoretical analyses of directional drift and feedback-gate sensitivity, and provides additional Travel trajectory analyses. The base cosine straightening loss follows \emph{Temporal Straightening for Latent Planning} (Wang et al., 2026), cited in the main manuscript. The geometric proofs use unit-vector identities, weighted Cauchy--Schwarz, the chain rule, and triangle inequalities.

CPI denotes curvature-guided planning imitation and FPR denotes feedback-guided planning refinement. The policies $\pi_\theta^0$, $\pi_\theta^{\mathrm{CPI}}$ and $\pi_\theta^{\mathrm{FPR}}$ are the initial, imitation and final checkpoints, respectively. For a trajectory of $T$ actions, write $z_j=\widetilde z_j^\theta\in\mathbb R^D$ in the fixed whitened space. Suppress the current policy's superscript $\theta$ on $v_j$, $u_j$ and $c_t$. The index $t$ identifies the final action of the window $(a_{t-2},a_{t-1},a_t)$ and the turn occurs at $z_{t-1}$.
\begin{align}
v_j&=z_{j+1}-z_j,&1&\le j<T,\\
f_\delta(v)&=\frac{v}{\sqrt{\|v\|_2^2+\delta^2}},&u_j&=f_\delta(v_j),\\
c_t&=1-\langle u_{t-2},u_{t-1}\rangle,&3&\le t\le T.
\end{align}
Here $\delta>0$. During gradient analysis, we hold the sampled trajectory, whitening statistics, step boundaries and FPR gates fixed. The Frobenius norm of the stacked representation $Z$ equals the Euclidean norm of its vectorization. In exact arithmetic, $\langle u_{t-2},u_{t-1}\rangle\in[-1,1]$, so $c_t\in[0,2]$.

For CPI and FPR, we apply LoRA to the query and value projections with scaling parameter 32 and zero dropout, using one update per expert trajectory in CPI and two per rollout group in FPR.

\section{Weighted control of directional drift}\label{sec:supp-drift}
\begin{theorem}[Weighted control of directional drift]\label{thm:drift}
For $1\le a<b<T$, suppose $\|v_j\|_2\ge m>0$ for $j=a,\ldots,b$. Write $d_j=v_j/\|v_j\|_2$, $\kappa=m^2/(m^2+\delta^2)$, $I=\{a+2,\ldots,b+1\}$, and $E_I=\sum_{t\in I}w_tc_t$ for fixed $w_t>0$. Then
\begin{equation}
\|d_b-d_a\|_2^2\le\frac{2}{\kappa}\left(\sum_{t\in I}w_t^{-1}\right)E_I.
\end{equation}
\end{theorem}
\begin{proof}
Let $\gamma_j=\|v_j\|_2/\sqrt{\|v_j\|_2^2+\delta^2}$. Then $u_j=\gamma_jd_j$, $0<\gamma_j<1$, and $\gamma_{t-2}\gamma_{t-1}\ge\kappa$ for $t\in I$. Since $\|d_j\|_2=1$,
\begin{align}
c_t
&=1-\gamma_{t-2}\gamma_{t-1}\langle d_{t-2},d_{t-1}\rangle\\
&=(1-\gamma_{t-2}\gamma_{t-1})+\gamma_{t-2}\gamma_{t-1}(1-\langle d_{t-2},d_{t-1}\rangle)\\
&\ge\frac{\kappa}{2}\|d_{t-1}-d_{t-2}\|_2^2.
\end{align}
The last step uses both $1-\gamma_{t-2}\gamma_{t-1}\ge0$ and $1-\langle d_{t-2},d_{t-1}\rangle=\frac12\|d_{t-1}-d_{t-2}\|_2^2$. Multiplying by $w_t$ and summing gives
\begin{equation}
\sum_{t\in I}w_t\|d_{t-1}-d_{t-2}\|_2^2\le\frac{2E_I}{\kappa}.
\end{equation}
By telescoping, the triangle inequality, and weighted Cauchy--Schwarz,
\begin{align}
\|d_b-d_a\|_2
&\le\sum_{t\in I}\|d_{t-1}-d_{t-2}\|_2\\
&=\sum_{t\in I}w_t^{-1/2}\bigl(w_t^{1/2}\|d_{t-1}-d_{t-2}\|_2\bigr)\\
&\le\left(\sum_{t\in I}w_t^{-1}\right)^{1/2}
\left(\sum_{t\in I}w_t\|d_{t-1}-d_{t-2}\|_2^2\right)^{1/2}.
\end{align}
Squaring and substituting the previous bound completes the proof.
\end{proof}

On a block of valid CPI windows, substituting $w_t=\omega_t\alpha_t^{\mathrm{CPI}}$ gives $\sum_{t\in I}w_t^{-1}\le(b-a)/(\omega_*\alpha_{\min})$, where $\omega_*=\min_{t\in I}\omega_t>0$. The bound uses the weights at a given policy. During CPI, gradients pass through $\alpha_t^{\mathrm{CPI}}$ while $\omega_t$ is detached. For FPR, $w_t=1$ gives directional control within nonexempt blocks. The factor $\kappa$ accounts for displacement stabilization.

\section{Sensitivity to feedback-gate errors}\label{sec:supp-gate}
\begin{theorem}[Sensitivity to feedback-gate errors]\label{thm:gate}
Fix a trajectory with $T\ge3$, let $S=\{3,\ldots,T\}$ and $n=T-2$, and consider two binary FPR gate assignments $e,e^\star$ that disagree at $H$ positions in $S$. We abbreviate $e_t^{\mathrm{FPR}}$ as $e_t$. Hold both assignments fixed within the update and define $L_e=n^{-1}\sum_{t\in S}(1-e_t)c_t$. Then
\begin{align}
|L_e-L_{e^\star}|&\le2H/n,\\
\|\nabla_ZL_e-\nabla_ZL_{e^\star}\|_F&\le\sqrt{6}H/(n\delta).
\end{align}
If $\|D_\theta\operatorname{vec}Z\|_{\rm op}\le B$, then
\begin{equation}
\|\nabla_\theta L_e-\nabla_\theta L_{e^\star}\|_2\le B\sqrt{6}H/(n\delta).
\end{equation}
\end{theorem}
\begin{proof}
Because $\|f_\delta(v)\|_2\le1$, we have $0\le c_t\le2$. Put $\mathcal E=\{t\in S:e_t\ne e_t^\star\}$, so $|\mathcal E|=H$. The common denominator and the fact that the gates are fixed imply
\begin{equation}
L_e-L_{e^\star}=\frac1n\sum_{t\in\mathcal E}(e_t^\star-e_t)c_t.
\end{equation}
The absolute value of each coefficient is one. The triangle inequality immediately yields the loss bound.

To bound gradients, differentiate the stabilized normalization:
\begin{equation}
J(v)=D f_\delta(v)=\frac{I}{\sqrt{\|v\|_2^2+\delta^2}}
-\frac{vv^\top}{(\|v\|_2^2+\delta^2)^{3/2}}.
\end{equation}
For $v\ne0$, its eigenvalue in the direction of $v$ is $\delta^2/(\|v\|_2^2+\delta^2)^{3/2}$; its orthogonal eigenvalues are $(\|v\|_2^2+\delta^2)^{-1/2}$. At $v=0$, $J(0)=I/\delta$. In every case $\|J(v)\|_{\rm op}\le1/\delta$.

For the window ending at $t$, let $p=\nabla_{v_{t-2}}c_t$ and $q=\nabla_{v_{t-1}}c_t$. The chain rule gives
\begin{equation}
p=-J(v_{t-2})^\top u_{t-1},\qquad q=-J(v_{t-1})^\top u_{t-2},
\end{equation}
so $\|p\|_2,\|q\|_2\le1/\delta$. The only nonzero blocks of the representation gradient are
\begin{equation}
\nabla_{z_{t-2}}c_t=-p,\qquad\nabla_{z_{t-1}}c_t=p-q,\qquad\nabla_{z_t}c_t=q.
\end{equation}
Consequently,
\begin{equation}
\|\nabla_Zc_t\|_F^2
=\|p\|_2^2+\|p-q\|_2^2+\|q\|_2^2\le6/\delta^2.
\end{equation}
Taking the difference of the two geometric gradients and applying the triangle inequality, including when turns overlap, gives
\begin{equation}
\|\nabla_ZL_e-\nabla_ZL_{e^\star}\|_F
\le\frac1n\sum_{t\in\mathcal E}\|\nabla_Zc_t\|_F
\le\frac{\sqrt6 H}{n\delta}.
\end{equation}
Finally, the parameter-gradient difference is the transpose of $D_\theta\operatorname{vec}Z$ applied to the vectorized representation-gradient difference. The operator-norm inequality gives the stated parameter bound.
\end{proof}

\clearpage
\section{Comparisons with ordinary imitation}
\label{sec:supp-sft-cases}
\begin{figure}[H]
\centering
\includegraphics[width=\textwidth]{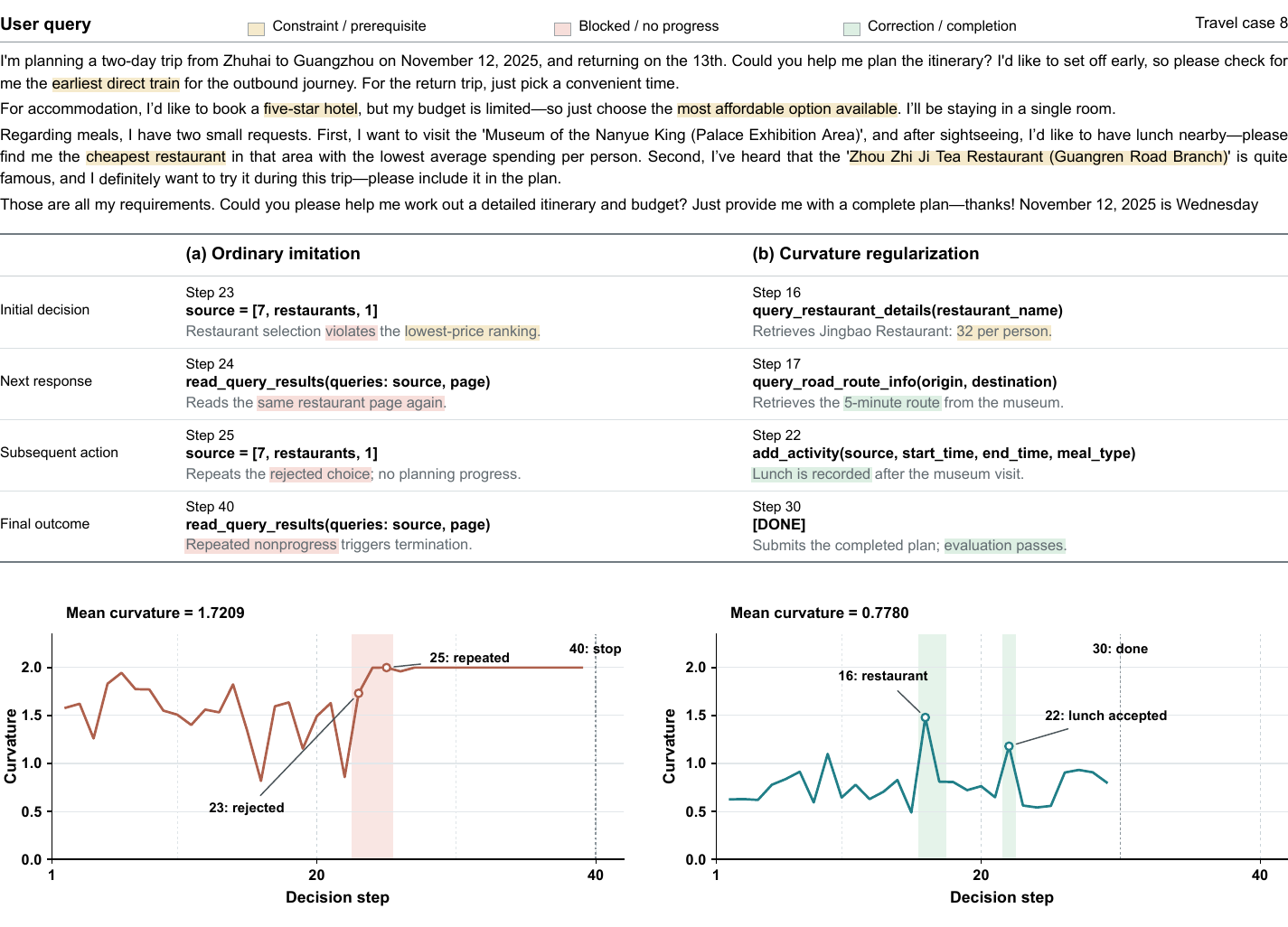}
\caption{Restaurant selection in Travel case \texttt{id\_8}. Ordinary imitation repeatedly selects a rejected source, while the regularized model checks and schedules an accepted restaurant.}
\label{fig:sft-case8}
\end{figure}

\begin{figure}[H]
\centering
\includegraphics[width=\textwidth]{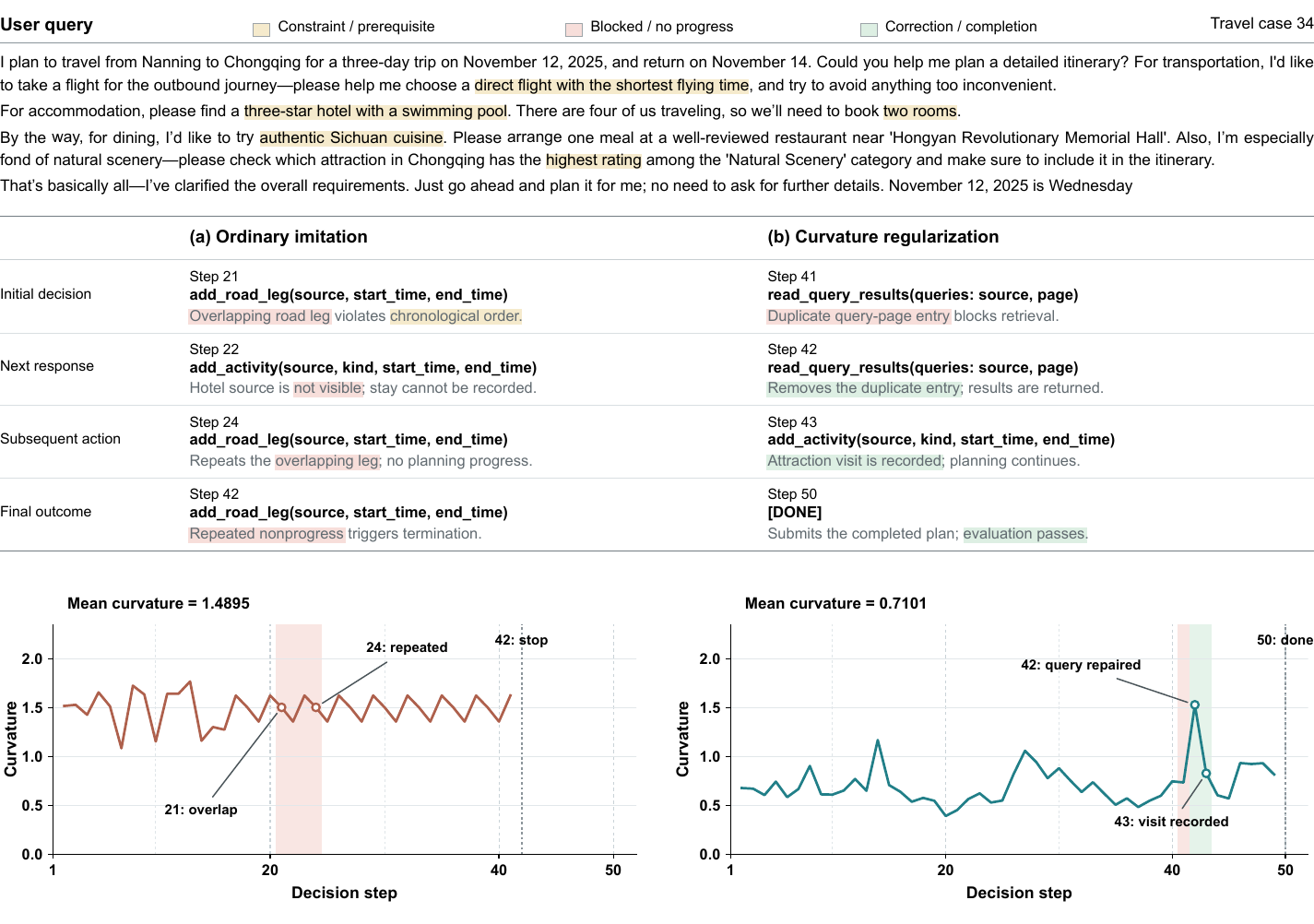}
\caption{Query correction in Travel case \texttt{id\_34}. Ordinary imitation repeats invalid planning operations. The regularized model removes a duplicate query reference at step 42, retrieves the results, and records the attraction at step 43.}
\label{fig:sft-case34}
\end{figure}

Figures~\ref{fig:sft-case8}--\ref{fig:sft-case34} compare ordinary imitation with fixed curvature regularization on two Travel queries, using the layout of the main-text case study. The complete query precedes paired actions, feedback, and turning curves over each recorded decision horizon. Yellow highlights constraints, red marks blocked or repeated actions, and green marks accepted actions or completion. The regularized checkpoints use fixed curvature regularization without exemptions. As in the main text, we measure turning as $1-\cos\psi_t$ between successive displacements of $L_2$-normalized pre-action hidden states.

\paragraph{Case behavior.}
Case \texttt{id\_8} contrasts repeated rejection of a restaurant choice with the selection and scheduling of an accepted restaurant. In case \texttt{id\_34}, ordinary imitation repeatedly submits invalid records, whereas the regularized model removes a duplicate query reference and continues planning.

\paragraph{Turning profiles.}
Shaded bands link selected actions to their decision indices. The turning score lies in $[0,2]$. Each curve retains its own decision horizon.

\section{Paired latent trajectory comparisons}
\label{sec:supp-paired-pca}
\begin{figure}[H]
\centering
\includegraphics[width=\textwidth]{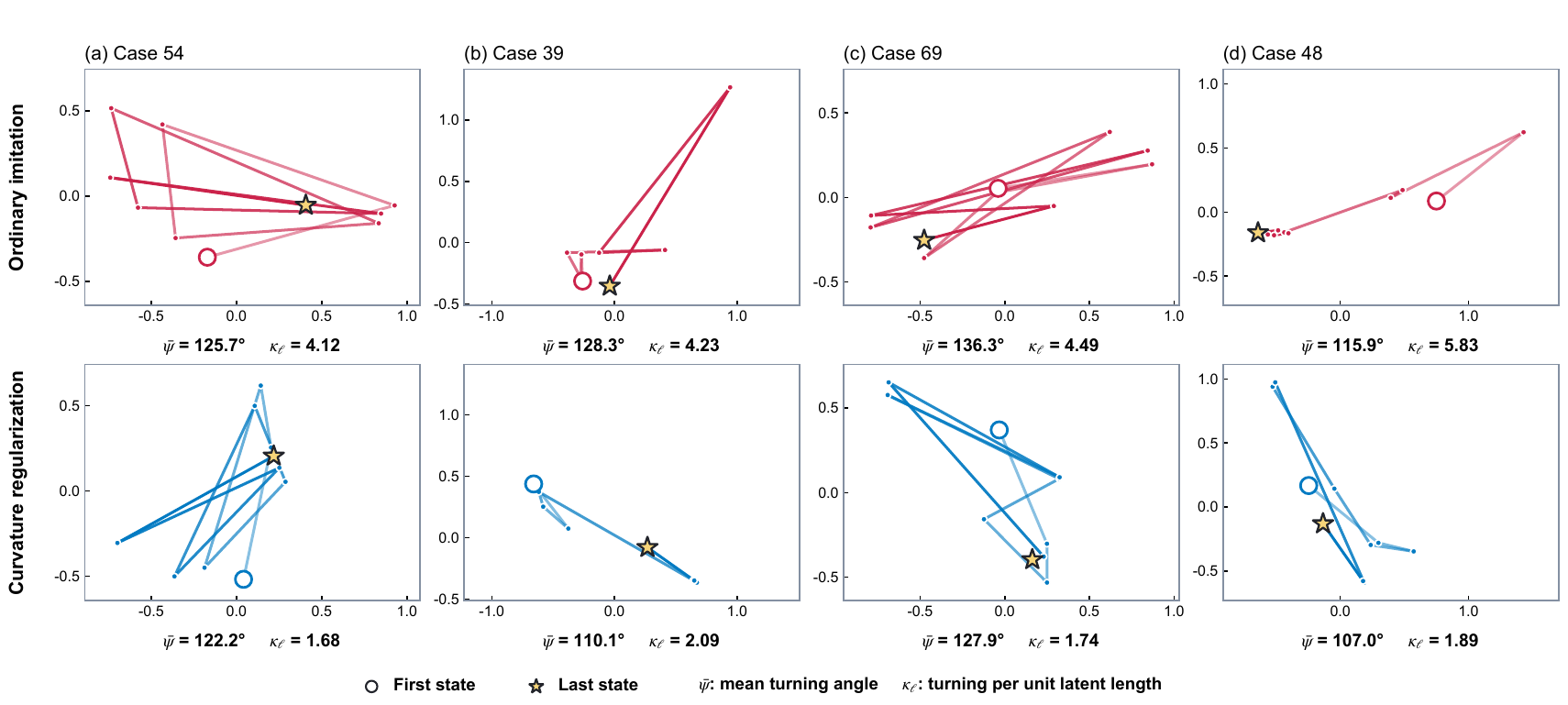}
\caption{Measured paired latent trajectories for Travel cases 54, 39, 69, and 48. Ordinary imitation appears above fixed curvature regularization. Each pair shares axis limits. We compute $\bar{\psi}$ and $\kappa_\ell$ on $L_2$-normalized hidden states before PCA.}
\label{fig:supp-pca1}
\end{figure}

\begin{figure}[H]
\centering
\includegraphics[width=\textwidth]{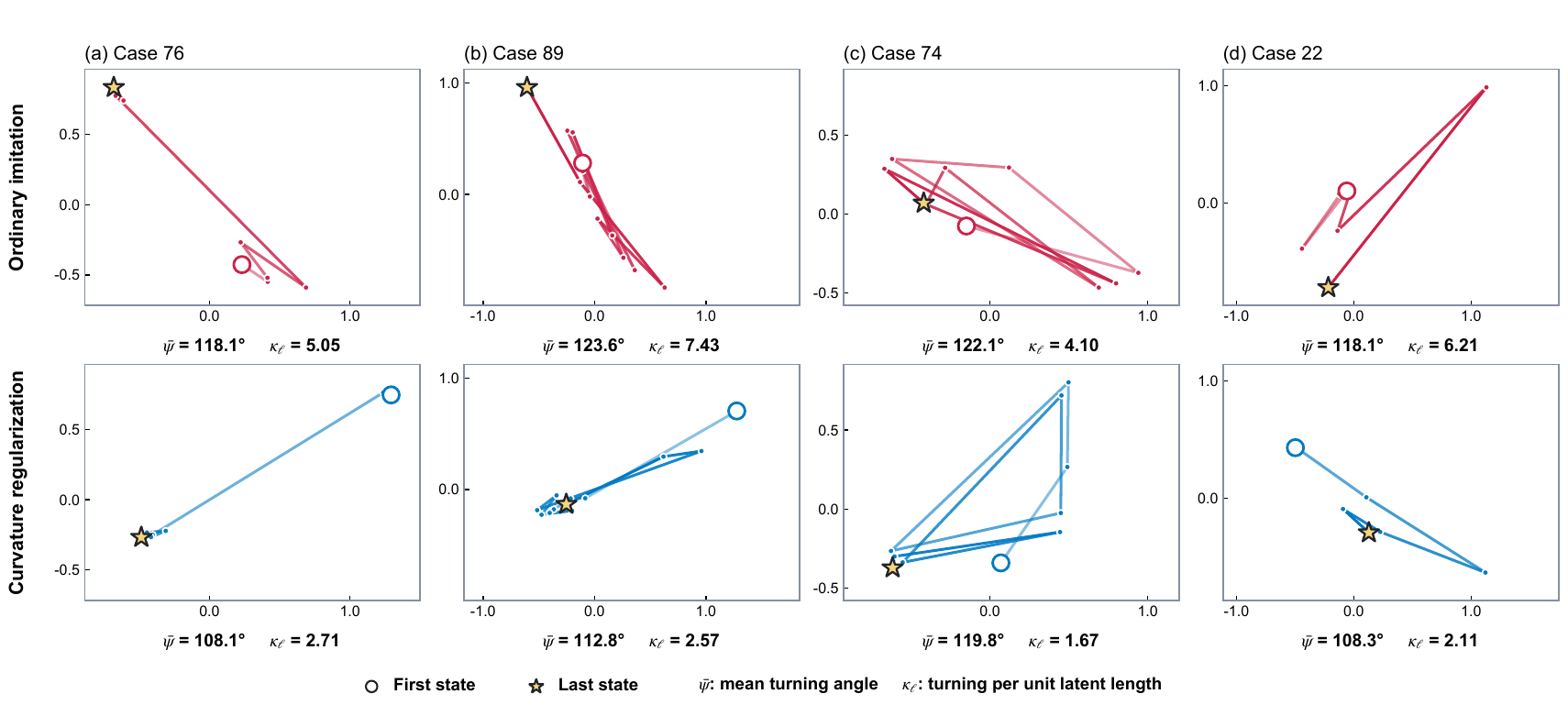}
\caption{Measured paired latent trajectories for Travel cases 76, 89, 74, and 22. Ordinary imitation appears above fixed curvature regularization. Each pair shares axis limits. We compute $\bar{\psi}$ and $\kappa_\ell$ on $L_2$-normalized hidden states before PCA.}
\label{fig:supp-pca2}
\end{figure}

\begin{figure}[H]
\centering
\includegraphics[width=\textwidth]{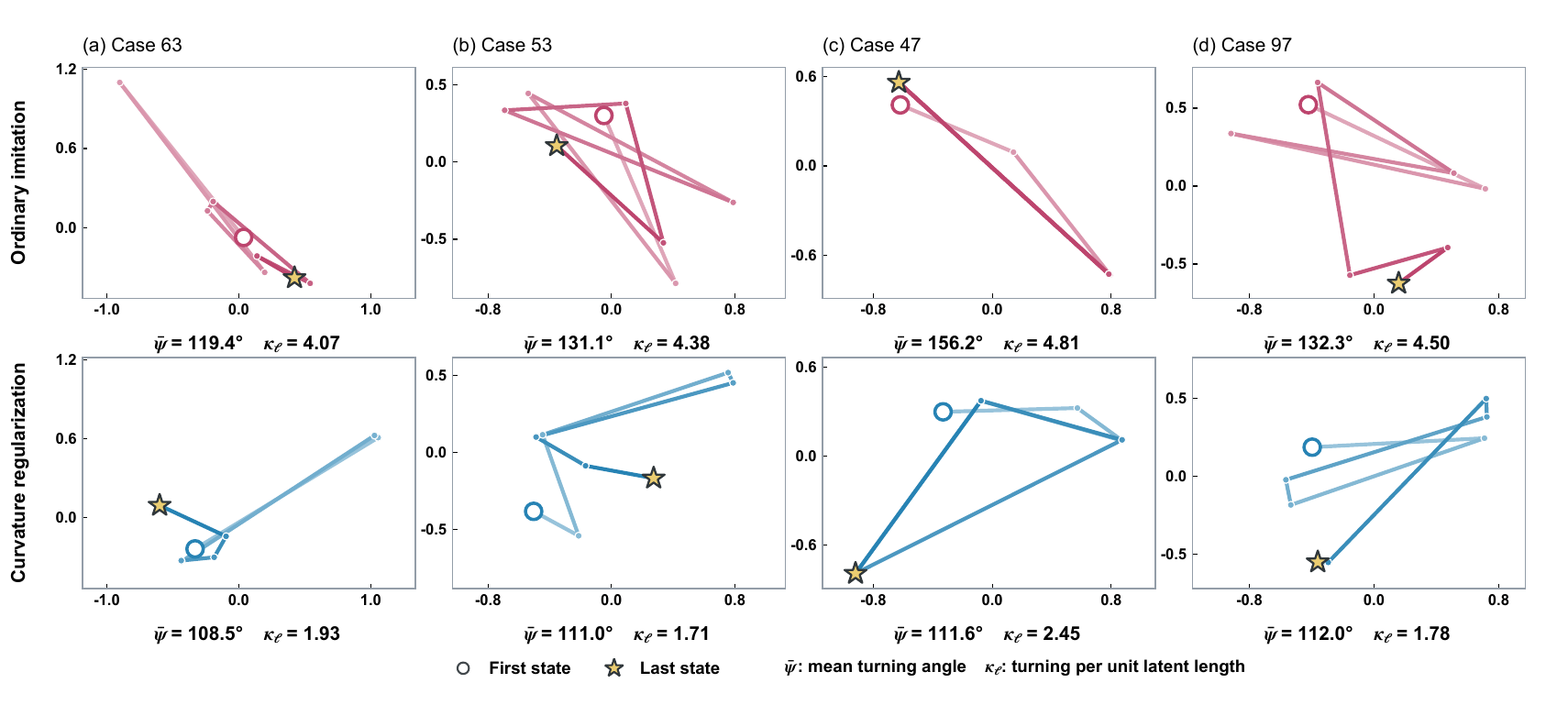}
\caption{Measured paired latent trajectories for Travel cases 63, 53, 47, and 97. Ordinary imitation appears above fixed curvature regularization. Each pair shares axis limits. We compute $\bar{\psi}$ and $\kappa_\ell$ on $L_2$-normalized hidden states before PCA.}
\label{fig:supp-pca3}
\end{figure}

\begin{figure}[H]
\centering
\includegraphics[width=\textwidth]{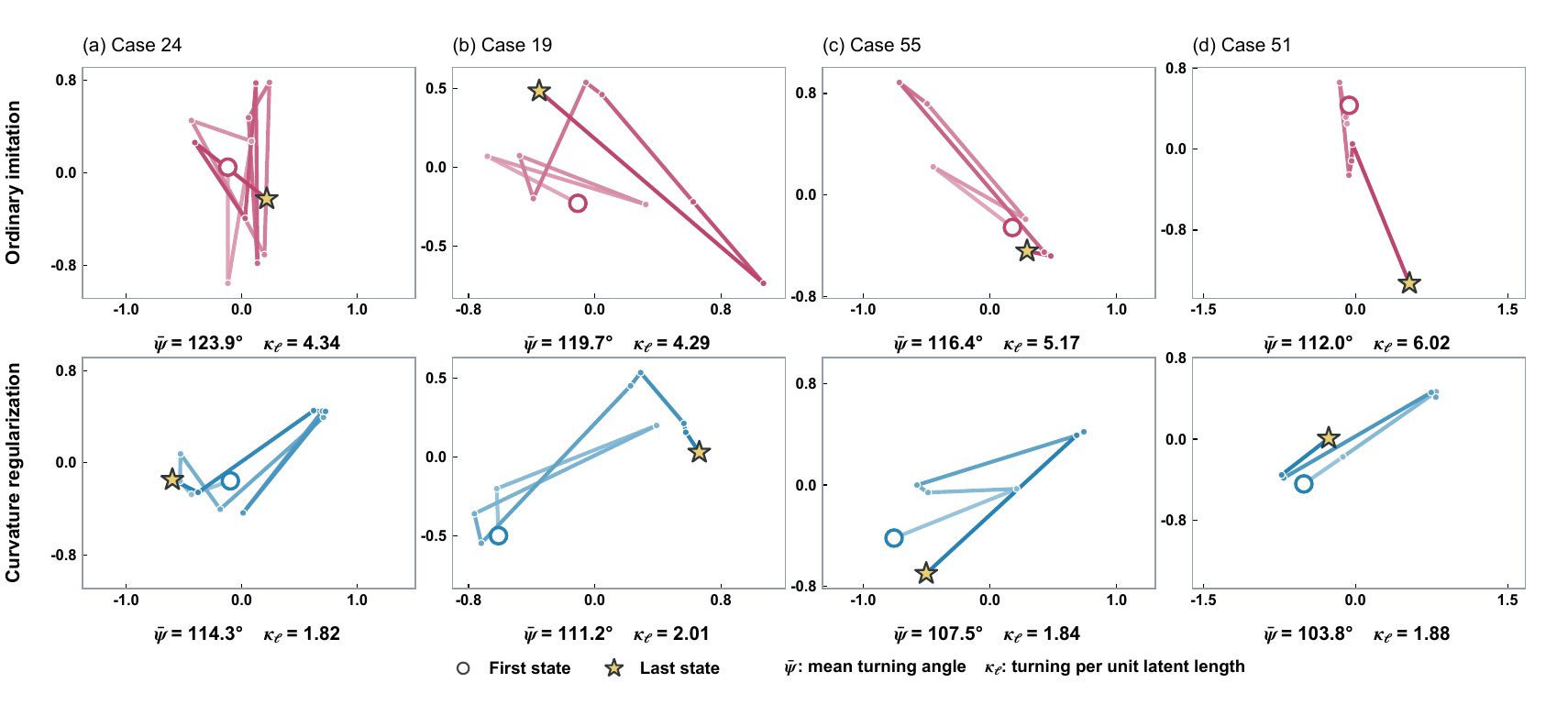}
\caption{Measured paired latent trajectories for Travel cases 24, 19, 55, and 51. Ordinary imitation appears above fixed curvature regularization. Each pair shares axis limits. We compute $\bar{\psi}$ and $\kappa_\ell$ on $L_2$-normalized hidden states before PCA.}
\label{fig:supp-pca4}
\end{figure}

Figures~\ref{fig:supp-pca1}--\ref{fig:supp-pca4} show measured trajectories for sixteen additional Travel cases, with ordinary imitation above and fixed curvature regularization without exemption below. We select continuous, equal-length local windows to illustrate differences in geometric regularity. Each trajectory is centered and scaled by its root-mean-square radius before joint PCA of the pair. Both paths share the same orientation. Paired panels share axis limits and equal scaling. Circles and stars mark the first and last states, and darker segments indicate later decisions. No intermediate states are removed or interpolated.

\paragraph{Geometric indicators.}
We compute the panel values before PCA in the space of normalized pre-action hidden states $\widehat h_j=h_j/\|h_j\|_2$. Let $s_j=\|\widehat h_{j+1}-\widehat h_j\|_2$ and let $\psi_t$ be the angle between the displacements $\widehat h_{t-1}-\widehat h_{t-2}$ and $\widehat h_t-\widehat h_{t-1}$. The set $\mathcal J$ contains the endpoints $3\le t\le T$ for which $s_{t-2}$ and $s_{t-1}$ both exceed $10^{-6}$. We report the mean turning angle $\bar{\psi}$ in degrees and turning per unit path length,
\[
\kappa_\ell=\frac{\sum_{t\in\mathcal J}\psi_t}
{\sum_{t\in\mathcal J}(s_{t-2}+s_{t-1})/2},
\]
where $\psi_t$ is expressed in radians. Lower values indicate fewer sharp reversals and less turning per unit distance, respectively. These selected windows characterize local geometry rather than aggregate task success; the separately scaled projections do not establish shorter paths in the original hidden space.

